\PassOptionsToPackage{bookmarks=true,bookmarksopen=true,bookmarksnumbered=true,pdfpagelabels=true,hyperfootnotes=false}{hyperref}
\documentclass[11pt,twocolumn]{article}
\usepackage[letterpaper,margin=.84in,top=.81in,bottom=.88in]{geometry}
\usepackage[T1]{fontenc}
\usepackage{lmodern,microtype,graphicx,booktabs,amsmath,amssymb,amsthm,xcolor}
\usepackage[numbers,sort&compress]{natbib}
\usepackage{hyperref}
\usepackage[font=small,labelfont=bf]{caption}
\definecolor{sea}{RGB}{7,99,93}
\definecolor{slate}{RGB}{19,45,63}
\hypersetup{colorlinks=true,linkcolor=sea,citecolor=sea,urlcolor=sea,pdftitle={Can a Driving World Model Take Both Exits? Shortcut Certificates, Interaction Thresholds, and Observer Error},pdfauthor={Tianyi Yang, Jiazhe Wang, Jianyun Xu},pdfkeywords={World models, counterfactual evaluation, autonomous driving, shortcut learning, identifiability, observer error}}
\input{glyphtounicode}
\expandafter\def\csname e@AgreeStopFP\endcsname{1}
\expandafter\def\csname e@AgreeStopUnknown\endcsname{44}
\expandafter\def\csname e@AlignedFront\endcsname{9}
\expandafter\def\csname e@AlignedMachineN\endcsname{10}
\expandafter\def\csname e@AlignedMachine\endcsname{0}
\expandafter\def\csname e@BiasAllAheadN\endcsname{291}
\expandafter\def\csname e@BiasAllAhead\endcsname{198}
\expandafter\def\csname e@BitBelow\endcsname{16}
\expandafter\def\csname e@BitCross\endcsname{54}
\expandafter\def\csname e@BitEmpty\endcsname{12}
\expandafter\def\csname e@BitFrozen\endcsname{70}
\expandafter\def\csname e@BitTraffic\endcsname{49}
\expandafter\def\csname e@BlindDirectionN\endcsname{60}
\expandafter\def\csname e@BlindSites\endcsname{30}
\expandafter\def\csname e@CenterCleanFN\endcsname{3}
\expandafter\def\csname e@CenterDay\endcsname{1.54}
\expandafter\def\csname e@CenterFastN\endcsname{16}
\expandafter\def\csname e@CenterNight\endcsname{4.23}
\expandafter\def\csname e@CentralObsAt_Fixed\endcsname{0}
\expandafter\def\csname e@CentralObsExclude\endcsname{17}
\expandafter\def\csname e@CentralObsFlips\endcsname{46}
\expandafter\def\csname e@CentralObsLarge\endcsname{1}
\expandafter\def\csname e@CentralObsPositive\endcsname{1}
\expandafter\def\csname e@CentralObsReverse\endcsname{15}
\expandafter\def\csname e@Cfixed30both\endcsname{60}
\expandafter\def\csname e@Cfixed30bothsites\endcsname{30}
\expandafter\def\csname e@Cfixed30deltaHi\endcsname{+5.92}
\expandafter\def\csname e@Cfixed30deltaLo\endcsname{+2.63}
\expandafter\def\csname e@Cfixed30delta\endcsname{+4.15}
\expandafter\def\csname e@Cfixed30fde\endcsname{7.81}
\expandafter\def\csname e@Cfixed30worse\endcsname{48}
\expandafter\def\csname e@Cfullboth\endcsname{16}
\expandafter\def\csname e@Cfullbothsites\endcsname{2}
\expandafter\def\csname e@Cfullfde\endcsname{3.66}
\expandafter\def\csname e@Cnativeboth\endcsname{0}
\expandafter\def\csname e@Cnativebothsites\endcsname{0}
\expandafter\def\csname e@Cnativefde\endcsname{4.52}
\expandafter\def\csname e@CollideClips\endcsname{106}
\expandafter\def\csname e@CollidePairs\endcsname{52}
\expandafter\def\csname e@Created\endcsname{11}
\expandafter\def\csname e@CropRowFixed\endcsname{67}
\expandafter\def\csname e@CropRowShifted\endcsname{0}
\expandafter\def\csname e@CropRow\endcsname{67}
\expandafter\def\csname e@CropThree\endcsname{29}
\expandafter\def\csname e@CrouteFullboth\endcsname{28}
\expandafter\def\csname e@CrouteFullbothsites\endcsname{8}
\expandafter\def\csname e@CrouteFullfde\endcsname{4.84}
\expandafter\def\csname e@CrouteSpeedboth\endcsname{8}
\expandafter\def\csname e@CrouteSpeedbothsites\endcsname{3}
\expandafter\def\csname e@CrouteSpeedfde\endcsname{11.64}
\expandafter\def\csname e@DayMiss\endcsname{3}
\expandafter\def\csname e@DayN\endcsname{61}
\expandafter\def\csname e@DayPos\endcsname{47}
\expandafter\def\csname e@DeltasurfaceHi\endcsname{+0.318}
\expandafter\def\csname e@DeltasurfaceLo\endcsname{+0.030}
\expandafter\def\csname e@Deltasurface\endcsname{+0.170}
\expandafter\def\csname e@Disappeared\endcsname{8}
\expandafter\def\csname e@DisplaycellsN\endcsname{280}
\expandafter\def\csname e@DisplaycellsPass\endcsname{46}
\expandafter\def\csname e@DisplaycellsUnknown\endcsname{0}
\expandafter\def\csname e@ExcludeLower\endcsname{-8.57}
\expandafter\def\csname e@ExcludeUpper\endcsname{17.14}
\expandafter\def\csname e@Expercomplete\endcsname{910}
\expandafter\def\csname e@Expereither\endcsname{2}
\expandafter\def\csname e@Expershort\endcsname{9}
\expandafter\def\csname e@FalseAgreeN\endcsname{10}
\expandafter\def\csname e@FalseAgree\endcsname{9}
\expandafter\def\csname e@FilmgeneratedMedianComplete\endcsname{69}
\expandafter\def\csname e@FilmgeneratedMedianPass\endcsname{0}
\expandafter\def\csname e@FilmgeneratedMedianUnknown\endcsname{0}
\expandafter\def\csname e@FilmgeneratedRangeComplete\endcsname{42}
\expandafter\def\csname e@FilmgeneratedRangePass\endcsname{0}
\expandafter\def\csname e@FilmgeneratedRangeUnknown\endcsname{3}
\expandafter\def\csname e@FilmoverlayMedianPass\endcsname{0}
\expandafter\def\csname e@FilmsTotal\endcsname{840}
\expandafter\def\csname e@FlipLower\endcsname{-16.07}
\expandafter\def\csname e@FlipUpper\endcsname{-5.00}
\expandafter\def\csname e@FrameBare1correct\endcsname{70}
\expandafter\def\csname e@FrameBare1open\endcsname{0}
\expandafter\def\csname e@FrameBare1wrong\endcsname{0}
\expandafter\def\csname e@FrameBare2correct\endcsname{70}
\expandafter\def\csname e@FrameBare2open\endcsname{0}
\expandafter\def\csname e@FrameBare2wrong\endcsname{0}
\expandafter\def\csname e@FrameBare3correct\endcsname{70}
\expandafter\def\csname e@FrameBare3open\endcsname{0}
\expandafter\def\csname e@FrameBare3wrong\endcsname{0}
\expandafter\def\csname e@FrameFast1correct\endcsname{43}
\expandafter\def\csname e@FrameFast1open\endcsname{22}
\expandafter\def\csname e@FrameFast1wrong\endcsname{5}
\expandafter\def\csname e@FrameFast2correct\endcsname{9}
\expandafter\def\csname e@FrameFast2open\endcsname{58}
\expandafter\def\csname e@FrameFast2wrong\endcsname{3}
\expandafter\def\csname e@FrameFast3correct\endcsname{4}
\expandafter\def\csname e@FrameFast3open\endcsname{66}
\expandafter\def\csname e@FrameFast3wrong\endcsname{0}
\expandafter\def\csname e@FramePark1correct\endcsname{70}
\expandafter\def\csname e@FramePark1open\endcsname{0}
\expandafter\def\csname e@FramePark1wrong\endcsname{0}
\expandafter\def\csname e@FramePark2correct\endcsname{70}
\expandafter\def\csname e@FramePark2open\endcsname{0}
\expandafter\def\csname e@FramePark2wrong\endcsname{0}
\expandafter\def\csname e@FramePark3correct\endcsname{64}
\expandafter\def\csname e@FramePark3open\endcsname{6}
\expandafter\def\csname e@FramePark3wrong\endcsname{0}
\expandafter\def\csname e@FrameRaw1correct\endcsname{51}
\expandafter\def\csname e@FrameRaw1open\endcsname{13}
\expandafter\def\csname e@FrameRaw1wrong\endcsname{6}
\expandafter\def\csname e@FrameRaw2correct\endcsname{19}
\expandafter\def\csname e@FrameRaw2open\endcsname{47}
\expandafter\def\csname e@FrameRaw2wrong\endcsname{4}
\expandafter\def\csname e@FrameRaw3correct\endcsname{8}
\expandafter\def\csname e@FrameRaw3fn\endcsname{4}
\expandafter\def\csname e@FrameRaw3open\endcsname{58}
\expandafter\def\csname e@FrameRaw3wrong\endcsname{4}
\expandafter\def\csname e@FreshFixedall\endcsname{0}
\expandafter\def\csname e@FreshSimplecorrect8\endcsname{420}
\expandafter\def\csname e@FreshSimpleeight\endcsname{0}
\expandafter\def\csname e@FreshSimplenear\endcsname{70}
\expandafter\def\csname e@FreshWideall\endcsname{70}
\expandafter\def\csname e@Freshbest\endcsname{367}
\expandafter\def\csname e@Freshboston\endcsname{31}
\expandafter\def\csname e@Freshcandidates\endcsname{571}
\expandafter\def\csname e@Freshcells\endcsname{1352}
\expandafter\def\csname e@Freshclock\endcsname{150.0}
\expandafter\def\csname e@Freshcolumns\endcsname{560}
\expandafter\def\csname e@Freshduplicates\endcsname{147}
\expandafter\def\csname e@Freshgeometryfail\endcsname{117}
\expandafter\def\csname e@Freshimages\endcsname{1014}
\expandafter\def\csname e@Freshlast\endcsname{401}
\expandafter\def\csname e@Freshlayouts\endcsname{169}
\expandafter\def\csname e@Freshn\endcsname{70}
\expandafter\def\csname e@Freshold\endcsname{61.6}
\expandafter\def\csname e@Fresholdsites\endcsname{237}
\expandafter\def\csname e@Freshother\endcsname{41}
\expandafter\def\csname e@Freshpeer\endcsname{62.3}
\expandafter\def\csname e@Freshsham\endcsname{24}
\expandafter\def\csname e@Freshsingapore\endcsname{39}
\expandafter\def\csname e@Freshupper\endcsname{1212}
\expandafter\def\csname e@GenerationcellsPass\endcsname{76}
\expandafter\def\csname e@GenerationcellsUnknown\endcsname{0}
\expandafter\def\csname e@Groupb4Joint\endcsname{0}
\expandafter\def\csname e@Groupb4Total\endcsname{19}
\expandafter\def\csname e@Groupb6Joint\endcsname{0}
\expandafter\def\csname e@Groupb6Total\endcsname{30}
\expandafter\def\csname e@HeldBandClear\endcsname{0}
\expandafter\def\csname e@HeldBandN\endcsname{32}
\expandafter\def\csname e@HeldBandNetN\endcsname{32}
\expandafter\def\csname e@HeldBandNew\endcsname{0}
\expandafter\def\csname e@HeldBand\endcsname{30}
\expandafter\def\csname e@HeldLowerN\endcsname{28}
\expandafter\def\csname e@HeldLower\endcsname{1}
\expandafter\def\csname e@HeldPeakLayer\endcsname{23}
\expandafter\def\csname e@HidestraightMissing\endcsname{1}
\expandafter\def\csname e@HidestraightPass\endcsname{37}
\expandafter\def\csname e@ImpactGain0Hi\endcsname{5.79}
\expandafter\def\csname e@ImpactGain0Lo\endcsname{3.73}
\expandafter\def\csname e@ImpactGain0\endcsname{4.65}
\expandafter\def\csname e@ImpactGain20\endcsname{1.39}
\expandafter\def\csname e@ImpactGain5\endcsname{3.39}
\expandafter\def\csname e@ImpactSwap0Hi\endcsname{9.10}
\expandafter\def\csname e@ImpactSwap0Lo\endcsname{6.68}
\expandafter\def\csname e@ImpactSwap0\endcsname{7.75}
\expandafter\def\csname e@Judgen\endcsname{700}
\expandafter\def\csname e@Judgesecond\endcsname{699}
\expandafter\def\csname e@LinkWsBoth\endcsname{1}
\expandafter\def\csname e@LinkWsExact\endcsname{9}
\expandafter\def\csname e@LinkWswrong\endcsname{4}
\expandafter\def\csname e@MedMistakes\endcsname{12}
\expandafter\def\csname e@MedianObsAt_Fixed\endcsname{0}
\expandafter\def\csname e@MedianObsExclude\endcsname{20}
\expandafter\def\csname e@MedianObsFlips\endcsname{17}
\expandafter\def\csname e@MedianObsLarge\endcsname{4}
\expandafter\def\csname e@MedianObsPositive\endcsname{6}
\expandafter\def\csname e@MedianObsReverse\endcsname{6}
\expandafter\def\csname e@MedianObsUp\endcsname{1}
\expandafter\def\csname e@MixX\endcsname{10}
\expandafter\def\csname e@NewRoadFilms\endcsname{384}
\expandafter\def\csname e@NightDrive\endcsname{14.20}
\expandafter\def\csname e@NightFloor\endcsname{11.05}
\expandafter\def\csname e@NightLong\endcsname{22.10}
\expandafter\def\csname e@NightMiss\endcsname{6}
\expandafter\def\csname e@NightN\endcsname{9}
\expandafter\def\csname e@NightPos\endcsname{7}
\expandafter\def\csname e@ObserverGap\endcsname{0.125}
\expandafter\def\csname e@ObserverOffset\endcsname{0.525}
\expandafter\def\csname e@OverlapAlwaysAdded\endcsname{13}
\expandafter\def\csname e@ParkDistanceHi\endcsname{13.22}
\expandafter\def\csname e@ParkDistanceLo\endcsname{9.96}
\expandafter\def\csname e@ParkDistance\endcsname{11.51}
\expandafter\def\csname e@ParkstillPass\endcsname{0}
\expandafter\def\csname e@ParkstraightPass\endcsname{44}
\expandafter\def\csname e@ParkturnPass\endcsname{0}
\expandafter\def\csname e@PathApartBothN\endcsname{32}
\expandafter\def\csname e@PathApartBoth\endcsname{0}
\expandafter\def\csname e@PathApartSide\endcsname{12}
\expandafter\def\csname e@PathRandSide\endcsname{1}
\expandafter\def\csname e@Pfullhist\endcsname{16}
\expandafter\def\csname e@Pilotcleanother\endcsname{54}
\expandafter\def\csname e@Pilotstraightfastfixed\endcsname{13}
\expandafter\def\csname e@Pilotstraightfastlost\endcsname{10}
\expandafter\def\csname e@Pilotstraightfastother\endcsname{53}
\expandafter\def\csname e@Pilotstraightmatchedparkedother\endcsname{66}
\expandafter\def\csname e@PlansflashCell1\endcsname{17}
\expandafter\def\csname e@PlanshistoryCell1\endcsname{40}
\expandafter\def\csname e@PlanshistoryJHi\endcsname{+0.447}
\expandafter\def\csname e@PlanshistoryJLo\endcsname{+0.178}
\expandafter\def\csname e@PlanshistoryJ\endcsname{+0.308}
\expandafter\def\csname e@PlanshistoryJoint\endcsname{0}
\expandafter\def\csname e@PlanshistoryTotal\endcsname{63}
\expandafter\def\csname e@PlansscreenCell1\endcsname{19}
\expandafter\def\csname e@Poldcenterhist\endcsname{4}
\expandafter\def\csname e@PoseError\endcsname{0.12}
\expandafter\def\csname e@PostAtLeastPass\endcsname{9}
\expandafter\def\csname e@PostAtLeastUnknown\endcsname{0}
\expandafter\def\csname e@PostexcludedCell0\endcsname{46}
\expandafter\def\csname e@PostexcludedCell1\endcsname{39}
\expandafter\def\csname e@PostexcludedCell2\endcsname{13}
\expandafter\def\csname e@PostexcludedCell3\endcsname{43}
\expandafter\def\csname e@PostexcludedJ\endcsname{-0.244}
\expandafter\def\csname e@PostexcludedJointUnknown\endcsname{0}
\expandafter\def\csname e@PostexcludedJoint\endcsname{0}
\expandafter\def\csname e@PostsparseCell0\endcsname{40}
\expandafter\def\csname e@PostsparseCell1\endcsname{44}
\expandafter\def\csname e@PostsparseCell2\endcsname{23}
\expandafter\def\csname e@PostsparseCell3\endcsname{37}
\expandafter\def\csname e@PostsparseJ\endcsname{-0.037}
\expandafter\def\csname e@PostsparseJointUnknown\endcsname{0}
\expandafter\def\csname e@PostsparseJoint\endcsname{0}
\expandafter\def\csname e@PostsurfaceCell0\endcsname{32}
\expandafter\def\csname e@PostsurfaceCell1\endcsname{48}
\expandafter\def\csname e@PostsurfaceCell2\endcsname{13}
\expandafter\def\csname e@PostsurfaceCell3\endcsname{43}
\expandafter\def\csname e@PostsurfaceJ\endcsname{-0.391}
\expandafter\def\csname e@PostsurfaceJointUnknown\endcsname{0}
\expandafter\def\csname e@PostsurfaceJoint\endcsname{0}
\expandafter\def\csname e@PreexcludedCell0\endcsname{35}
\expandafter\def\csname e@PreexcludedCell1\endcsname{57}
\expandafter\def\csname e@PreexcludedCell2\endcsname{17}
\expandafter\def\csname e@PreexcludedCell3\endcsname{39}
\expandafter\def\csname e@PreexcludedJ\endcsname{-0.162}
\expandafter\def\csname e@PreexcludedJointUnknown\endcsname{0}
\expandafter\def\csname e@PreexcludedJoint\endcsname{0}
\expandafter\def\csname e@PresparseCell0\endcsname{36}
\expandafter\def\csname e@PresparseCell1\endcsname{54}
\expandafter\def\csname e@PresparseCell2\endcsname{25}
\expandafter\def\csname e@PresparseCell3\endcsname{34}
\expandafter\def\csname e@PresparseJ\endcsname{-0.037}
\expandafter\def\csname e@PresparseJointUnknown\endcsname{0}
\expandafter\def\csname e@PresparseJoint\endcsname{0}
\expandafter\def\csname e@PresurfaceCell0\endcsname{28}
\expandafter\def\csname e@PresurfaceCell1\endcsname{62}
\expandafter\def\csname e@PresurfaceCell2\endcsname{17}
\expandafter\def\csname e@PresurfaceCell3\endcsname{39}
\expandafter\def\csname e@PresurfaceEightUnknown\endcsname{0}
\expandafter\def\csname e@PresurfaceEight\endcsname{0}
\expandafter\def\csname e@PresurfaceJ\endcsname{-0.221}
\expandafter\def\csname e@PresurfaceJointUnknown\endcsname{0}
\expandafter\def\csname e@PresurfaceJoint\endcsname{0}
\expandafter\def\csname e@PresurfaceLevel\endcsname{2}
\expandafter\def\csname e@PresurfaceTotal\endcsname{70}
\expandafter\def\csname e@PropMix\endcsname{12}
\expandafter\def\csname e@ProposalFixed\endcsname{0}
\expandafter\def\csname e@ProposalGo\endcsname{32}
\expandafter\def\csname e@ProposalLine\endcsname{6}
\expandafter\def\csname e@ProposalNull\endcsname{10}
\expandafter\def\csname e@ProposalOrder\endcsname{7}
\expandafter\def\csname e@ProposalOverlap\endcsname{16}
\expandafter\def\csname e@ProposalStraight\endcsname{27}
\expandafter\def\csname e@ProposalWait\endcsname{47}
\expandafter\def\csname e@PublicEnd\endcsname{14.87}
\expandafter\def\csname e@PublicGrid\endcsname{29}
\expandafter\def\csname e@PublicHard\endcsname{2}
\expandafter\def\csname e@PublicLower\endcsname{0.481}
\expandafter\def\csname e@PublicNewLength\endcsname{14.87545}
\expandafter\def\csname e@PublicOldLength\endcsname{11.23969}
\expandafter\def\csname e@PublicOpt\endcsname{30}
\expandafter\def\csname e@PublicStart\endcsname{12.76}
\expandafter\def\csname e@PublicStricter\endcsname{13.43}
\expandafter\def\csname e@PublicUpper\endcsname{0.483}
\expandafter\def\csname e@PublicWitness\endcsname{11.2393}
\expandafter\def\csname e@Pxcenterhist\endcsname{7}
\expandafter\def\csname e@Pycenterhist\endcsname{14}
\expandafter\def\csname e@RawMistakes\endcsname{6}
\expandafter\def\csname e@RaysMobile\endcsname{22}
\expandafter\def\csname e@RaysReach\endcsname{5}
\expandafter\def\csname e@ReadFastcenterfp\endcsname{16}
\expandafter\def\csname e@ReadFastcentertp\endcsname{54}
\expandafter\def\csname e@ReadFastcenterun\endcsname{0}
\expandafter\def\csname e@ReadFastcenterup\endcsname{0}
\expandafter\def\csname e@ReadFastgapfp\endcsname{0}
\expandafter\def\csname e@ReadFastgaptp\endcsname{10}
\expandafter\def\csname e@ReadFastgapun\endcsname{16}
\expandafter\def\csname e@ReadFastgapup\endcsname{44}
\expandafter\def\csname e@ReadFastonefp\endcsname{0}
\expandafter\def\csname e@ReadFastonetp\endcsname{9}
\expandafter\def\csname e@ReadFastoneun\endcsname{16}
\expandafter\def\csname e@ReadFastoneup\endcsname{45}
\expandafter\def\csname e@ReadFastpointfp\endcsname{0}
\expandafter\def\csname e@ReadFastpointtp\endcsname{4}
\expandafter\def\csname e@ReadFastpointun\endcsname{16}
\expandafter\def\csname e@ReadFastpointup\endcsname{49}
\expandafter\def\csname e@ReadFastthreefp\endcsname{7}
\expandafter\def\csname e@ReadFastthreetp\endcsname{45}
\expandafter\def\csname e@ReadFastthreeun\endcsname{9}
\expandafter\def\csname e@ReadFastthreeup\endcsname{9}
\expandafter\def\csname e@ReadFasttypicalfp\endcsname{2}
\expandafter\def\csname e@ReadFasttypicalonefp\endcsname{2}
\expandafter\def\csname e@ReadFasttypicalonetp\endcsname{44}
\expandafter\def\csname e@ReadFasttypicaloneun\endcsname{1}
\expandafter\def\csname e@ReadFasttypicaloneup\endcsname{1}
\expandafter\def\csname e@ReadFasttypicaltp\endcsname{44}
\expandafter\def\csname e@ReadFasttypicalun\endcsname{1}
\expandafter\def\csname e@ReadFasttypicalup\endcsname{0}
\expandafter\def\csname e@ReadGlobalKHi\endcsname{0.958}
\expandafter\def\csname e@ReadGlobalKLo\endcsname{0.698}
\expandafter\def\csname e@ReadGlobalK\endcsname{0.839}
\expandafter\def\csname e@ReadGlobalN\endcsname{70}
\expandafter\def\csname e@ReadGlobal\endcsname{63}
\expandafter\def\csname e@ReadParkcenterfp\endcsname{44}
\expandafter\def\csname e@ReadParkcentertp\endcsname{0}
\expandafter\def\csname e@ReadParkcenterun\endcsname{0}
\expandafter\def\csname e@ReadParkcenterup\endcsname{0}
\expandafter\def\csname e@ReadParkgapfp\endcsname{0}
\expandafter\def\csname e@ReadParkgaptp\endcsname{0}
\expandafter\def\csname e@ReadParkgapun\endcsname{38}
\expandafter\def\csname e@ReadParkgapup\endcsname{0}
\expandafter\def\csname e@ReadParkonefp\endcsname{0}
\expandafter\def\csname e@ReadParkonetp\endcsname{0}
\expandafter\def\csname e@ReadParkoneun\endcsname{38}
\expandafter\def\csname e@ReadParkoneup\endcsname{0}
\expandafter\def\csname e@ReadParkpointfp\endcsname{0}
\expandafter\def\csname e@ReadParkpointtp\endcsname{0}
\expandafter\def\csname e@ReadParkpointun\endcsname{47}
\expandafter\def\csname e@ReadParkpointup\endcsname{0}
\expandafter\def\csname e@ReadParkthreefp\endcsname{1}
\expandafter\def\csname e@ReadParkthreetp\endcsname{0}
\expandafter\def\csname e@ReadParkthreeun\endcsname{44}
\expandafter\def\csname e@ReadParkthreeup\endcsname{0}
\expandafter\def\csname e@ReadParktypicalfp\endcsname{0}
\expandafter\def\csname e@ReadParktypicalonefp\endcsname{0}
\expandafter\def\csname e@ReadParktypicalonetp\endcsname{0}
\expandafter\def\csname e@ReadParktypicaloneun\endcsname{0}
\expandafter\def\csname e@ReadParktypicaloneup\endcsname{0}
\expandafter\def\csname e@ReadParktypicaltp\endcsname{0}
\expandafter\def\csname e@ReadParktypicalun\endcsname{0}
\expandafter\def\csname e@ReadParktypicalup\endcsname{0}
\expandafter\def\csname e@ReadRawcenterfp\endcsname{3}
\expandafter\def\csname e@ReadRawcentertp\endcsname{51}
\expandafter\def\csname e@ReadRawcenterun\endcsname{0}
\expandafter\def\csname e@ReadRawcenterup\endcsname{0}
\expandafter\def\csname e@ReadRawgapfp\endcsname{2}
\expandafter\def\csname e@ReadRawgaptp\endcsname{41}
\expandafter\def\csname e@ReadRawgapun\endcsname{5}
\expandafter\def\csname e@ReadRawgapup\endcsname{7}
\expandafter\def\csname e@ReadRawonefp\endcsname{2}
\expandafter\def\csname e@ReadRawonetp\endcsname{41}
\expandafter\def\csname e@ReadRawoneun\endcsname{5}
\expandafter\def\csname e@ReadRawoneup\endcsname{7}
\expandafter\def\csname e@ReadRawpointfp\endcsname{3}
\expandafter\def\csname e@ReadRawpointtp\endcsname{44}
\expandafter\def\csname e@ReadRawpointun\endcsname{1}
\expandafter\def\csname e@ReadRawpointup\endcsname{2}
\expandafter\def\csname e@ReadRawthreefp\endcsname{2}
\expandafter\def\csname e@ReadRawthreetp\endcsname{31}
\expandafter\def\csname e@ReadRawthreeun\endcsname{2}
\expandafter\def\csname e@ReadRawthreeup\endcsname{23}
\expandafter\def\csname e@ReadRawtypicalfn\endcsname{9}
\expandafter\def\csname e@ReadRawtypicalfp\endcsname{3}
\expandafter\def\csname e@ReadRawtypicalminimum\endcsname{1}
\expandafter\def\csname e@ReadRawtypicalonefp\endcsname{3}
\expandafter\def\csname e@ReadRawtypicalonetp\endcsname{45}
\expandafter\def\csname e@ReadRawtypicaloneun\endcsname{0}
\expandafter\def\csname e@ReadRawtypicaloneup\endcsname{3}
\expandafter\def\csname e@ReadRawtypicaltp\endcsname{45}
\expandafter\def\csname e@ReadRawtypicalun\endcsname{0}
\expandafter\def\csname e@ReadRawtypicalup\endcsname{0}
\expandafter\def\csname e@ReadShortthreeun\endcsname{9}
\expandafter\def\csname e@ReadTrafficthreeun\endcsname{2}
\expandafter\def\csname e@RegionFilmsComplete\endcsname{14}
\expandafter\def\csname e@RegionFilmsPass\endcsname{0}
\expandafter\def\csname e@RegionFilmsUnknown\endcsname{22}
\expandafter\def\csname e@Retained\endcsname{9}
\expandafter\def\csname e@RoadcentralError\endcsname{5.44}
\expandafter\def\csname e@RoadprojectedError\endcsname{3.65}
\expandafter\def\csname e@RoadrawError\endcsname{1.88}
\expandafter\def\csname e@RoadrawFN\endcsname{3}
\expandafter\def\csname e@RoadrawFP\endcsname{3}
\expandafter\def\csname e@Roadsblockedwindows\endcsname{670}
\expandafter\def\csname e@Roadsemptywindows\endcsname{638}
\expandafter\def\csname e@Roadsminimummetres\endcsname{9.19}
\expandafter\def\csname e@Roadsorientationmatchedpairs\endcsname{138}
\expandafter\def\csname e@SconfirmationArca\endcsname{29.67}
\expandafter\def\csname e@SconfirmationArcb\endcsname{82.49}
\expandafter\def\csname e@SdevelopmentArca\endcsname{29.20}
\expandafter\def\csname e@SdevelopmentArcb\endcsname{55.86}
\expandafter\def\csname e@Sequencegenerateddifferent\endcsname{1}
\expandafter\def\csname e@Sequencegeneratedfixed\endcsname{20}
\expandafter\def\csname e@Sequencegeneratedfree\endcsname{14}
\expandafter\def\csname e@Sequencegeneratedlive\endcsname{65}
\expandafter\def\csname e@Sequencegeneratedterminal\endcsname{-0.208}
\expandafter\def\csname e@Sequenceoverlaydifferent\endcsname{0}
\expandafter\def\csname e@Sequenceoverlayfixed\endcsname{15}
\expandafter\def\csname e@Sequenceoverlaylive\endcsname{60}
\expandafter\def\csname e@Sequenceoverlayterminal\endcsname{-0.391}
\expandafter\def\csname e@Sequencepairedboth\endcsname{5}
\expandafter\def\csname e@Sequencepairedexpected\endcsname{3.000}
\expandafter\def\csname e@Sequencepairedoverlap_tail\endcsname{0.138}
\expandafter\def\csname e@Signalfour\endcsname{5}
\expandafter\def\csname e@Signaltwo\endcsname{2}
\expandafter\def\csname e@Signsuccessnegative\endcsname{14}
\expandafter\def\csname e@SnapshotFilter200BothN\endcsname{40}
\expandafter\def\csname e@SnapshotFilter200Both\endcsname{1}
\expandafter\def\csname e@SnapshotFilter200Own\endcsname{4.05}
\expandafter\def\csname e@SnapshotFilter200SingleN\endcsname{80}
\expandafter\def\csname e@SnapshotFilter200Single\endcsname{35}
\expandafter\def\csname e@SnapshotFilter400BothN\endcsname{40}
\expandafter\def\csname e@SnapshotFilter400Both\endcsname{0}
\expandafter\def\csname e@SnapshotFilter400Cruise\endcsname{10.3}
\expandafter\def\csname e@SnapshotFilter400Fork\endcsname{10.18}
\expandafter\def\csname e@SnapshotFilter400Own\endcsname{4.05}
\expandafter\def\csname e@SnapshotFilter400SingleN\endcsname{80}
\expandafter\def\csname e@SnapshotFilter400Single\endcsname{34}
\expandafter\def\csname e@SnapshotPlain200BothN\endcsname{40}
\expandafter\def\csname e@SnapshotPlain200Both\endcsname{1}
\expandafter\def\csname e@SnapshotPlain200Own\endcsname{3.95}
\expandafter\def\csname e@SnapshotPlain200SingleN\endcsname{80}
\expandafter\def\csname e@SnapshotPlain200Single\endcsname{37}
\expandafter\def\csname e@SnapshotPlain400BothN\endcsname{40}
\expandafter\def\csname e@SnapshotPlain400Both\endcsname{1}
\expandafter\def\csname e@SnapshotPlain400Own\endcsname{3.93}
\expandafter\def\csname e@SnapshotPlain400SingleN\endcsname{80}
\expandafter\def\csname e@SnapshotPlain400Single\endcsname{36}
\expandafter\def\csname e@SparseprojectedMissing\endcsname{41}
\expandafter\def\csname e@Stighta\endcsname{31.67}
\expandafter\def\csname e@Stightb\endcsname{80.49}
\expandafter\def\csname e@StopApartBoth\endcsname{25}
\expandafter\def\csname e@StopRandBoth\endcsname{2}
\expandafter\def\csname e@Stopposescomplete\endcsname{3801}
\expandafter\def\csname e@Stopsampledempty\endcsname{22}
\expandafter\def\csname e@Stopsampledtraffic\endcsname{51}
\expandafter\def\csname e@Stopsubsetscrossorapproach\endcsname{32}
\expandafter\def\csname e@Stopsubsetsoncenter\endcsname{20}
\expandafter\def\csname e@Stopwindowsempty\endcsname{638}
\expandafter\def\csname e@Stopwindowstraffic\endcsname{585}
\expandafter\def\csname e@StripCentral\endcsname{13.46}
\expandafter\def\csname e@StripClean\endcsname{9.42}
\expandafter\def\csname e@StripDisplay\endcsname{0.80}
\expandafter\def\csname e@StripError\endcsname{4.31}
\expandafter\def\csname e@StripLine\endcsname{5.20}
\expandafter\def\csname e@StripRepair\endcsname{0.00}
\expandafter\def\csname e@Swapgowait0\endcsname{24}
\expandafter\def\csname e@Swapgowait1\endcsname{23}
\expandafter\def\csname e@Swapwaitgo0\endcsname{0}
\expandafter\def\csname e@Swapwaitgo1\endcsname{0}
\expandafter\def\csname e@TimeDay\endcsname{1.26}
\expandafter\def\csname e@TimeNight\endcsname{10.63}
\expandafter\def\csname e@Tolfixed304\endcsname{13}
\expandafter\def\csname e@Tolfull4\endcsname{10}
\expandafter\def\csname e@Toloracle4\endcsname{27}
\expandafter\def\csname e@TrackstraightMissing\endcsname{42}
\expandafter\def\csname e@TrackstraightPass\endcsname{0}
\expandafter\def\csname e@TruthPass\endcsname{54}
\expandafter\def\csname e@Viewmeasuredpassed\endcsname{70}
\expandafter\def\csname e@Viewnominalnear\endcsname{14}
\expandafter\def\csname e@Viewnominalpassed\endcsname{0}
\expandafter\def\csname e@Viewstationnear\endcsname{70}
\expandafter\def\csname e@Viewstationpassed\endcsname{0}
\expandafter\def\csname e@Viewtransferassigned\endcsname{2028}
\expandafter\def\csname e@Viewtransfercorrect\endcsname{2020}
\expandafter\def\csname e@Viewtransferpassed\endcsname{67}
\expandafter\def\csname e@VistaFourJoint\endcsname{0}
\expandafter\def\csname e@VistaFourTotal\endcsname{19}
\expandafter\def\csname e@VistaOffJoint\endcsname{0}
\expandafter\def\csname e@VistaOffTotal\endcsname{24}
\expandafter\def\csname e@VistaPlannerJoint\endcsname{0}
\expandafter\def\csname e@VistaPlannerTotal\endcsname{63}
\expandafter\def\csname e@VistaSixJoint\endcsname{0}
\expandafter\def\csname e@VistaSixTotal\endcsname{30}
\expandafter\def\csname e@Wclusters\endcsname{10}
\expandafter\def\csname e@WinsGain0N\endcsname{28}
\expandafter\def\csname e@WinsGain0\endcsname{28}
\expandafter\def\csname e@WitnessA\endcsname{0.900}
\expandafter\def\csname e@WitnessB\endcsname{0.400}
\expandafter\def\csname e@WitnessC\endcsname{0.400}
\expandafter\def\csname e@WitnessD\endcsname{0.650}
\expandafter\def\csname e@Writehistory\endcsname{-3.140}
\expandafter\def\csname e@Writeprevious\endcsname{-4.069}
\expandafter\def\csname e@WritetotalHi\endcsname{-6.198}
\expandafter\def\csname e@WritetotalLo\endcsname{-8.199}
\expandafter\def\csname e@Writetotal\endcsname{-7.208}
\expandafter\def\csname e@WsJHi\endcsname{+1.151}
\expandafter\def\csname e@WsJLo\endcsname{+0.305}
\expandafter\def\csname e@WsJ\endcsname{+0.693}
\expandafter\def\csname e@WsJoint\endcsname{0}
\expandafter\def\csname e@WsN\endcsname{20}
\expandafter\def\csname e@Wsaimedblock\endcsname{2}
\expandafter\def\csname e@WsallblockLine\endcsname{40}
\expandafter\def\csname e@Wsallclean\endcsname{10}
\expandafter\def\csname e@Wsalln\endcsname{40}
\expandafter\def\csname e@ZeroAtA\endcsname{20}
\expandafter\def\csname e@ZeroAtB\endcsname{16}
\expandafter\def\csname e@ZeroAtC\endcsname{14}
\expandafter\def\csname e@ZeroAtD\endcsname{15}
\expandafter\def\csname e@ZeroAtE\endcsname{11}
\expandafter\def\csname e@ZeroAtF\endcsname{20}

\newcommand{\Metric}[1]{\ifcsname e@#1\endcsname\csname e@#1\endcsname\else\PackageError{evidence}{Undefined metric #1}{}\fi}
\newcommand{\rangeval}[2]{\ensuremath{[{#1},\,{#2}]}}

\newtheorem{theorem}{Theorem}
\newtheorem{proposition}{Proposition}
\begin{document}
\twocolumn[{
\begin{center}
{\color{sea}\small\bfseries TECHNICAL REPORT \quad $\cdot$ \quad COUNTERFACTUAL EVALUATION \quad $\cdot$ \quad DECEMBER 2026\par}
\vspace{4pt}
{\color{slate}\LARGE\bfseries Can a Driving World Model Take Both Exits?\par}
\vspace{3pt}
{\color{slate}\large\bfseries Shortcut Certificates, Interaction Thresholds, and Observer Error\par}
\vspace{6pt}
{\large\bfseries Tianyi Yang \qquad Jiazhe Wang \qquad Jianyun Xu\par}
\vspace{3pt}
Hello Robotaxi
\end{center}
\begin{center}
\begin{minipage}{.92\textwidth}
{\color{sea}\bfseries Abstract}\quad If a driving model takes either exit on request, did it need to see the road? A camera-blind rule solves all \Metric{BlindDirectionN} paired histories at every travel distance from \Metric{SconfirmationArca} to \Metric{SconfirmationArcb} metres. We test which inputs a task requires, which interactions its scores imply, and how motion is measured. The same limit applies at both ends. Identical detections with opposite targets defeat every deterministic box-only predictor on all \Metric{Freshn} public sites. At two night sites the fitted motion record is identical for a drive and its stationary replay, defeating every deterministic reader of that record. Between these limits we derive sharp thresholds for ruling out additive explanations and for passing all four decisions when either branch can be blocked. Editing Vista films after generation exposes a trade-off. A temporal median reduces binary changes from \Metric{CentralObsFlips} to \Metric{MedianObsFlips} of \Metric{DisplaycellsN}, yet falsely rules out a monotone response to a sum at \Metric{MedianObsExclude} sites versus \Metric{CentralObsExclude}. It eliminates \Metric{ParkstraightPass} false crossings on \Metric{Freshn} frozen cameras while misses on real drives rise from \Metric{CenterCleanFN} to \Metric{ReadRawtypicalfn}. Together, these bounds define a three-stage counterfactual identifiability audit separating channel sufficiency, decision interaction, and observer reliability.

\end{minipage}
\end{center}
\vspace{0pt}
}]
\section{Introduction}
At a fork we ask for the left exit and watch the forecast turn left. We request the right exit from the same starting point and it turns right. This defeats a predictor that ignores the command. It leaves another explanation intact. The command alone could describe both branches well enough to draw either future.

\begin{figure}[ht]
\centering\includegraphics[width=.94\linewidth]{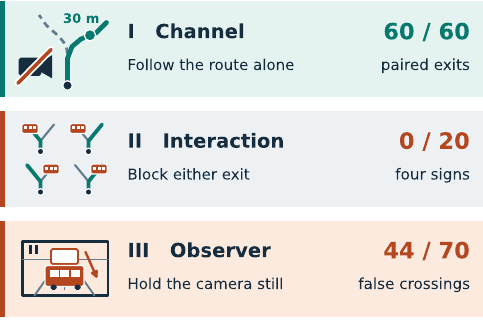}
\caption{\textbf{Three tests of the evidence.} Top, a camera-blind rule. Middle, four decisions per history under steering. Bottom, a moving foreground on a fixed camera. Each test has its own denominator.}\label{overview}
\end{figure}

Now park a bus across one branch. A driver requesting that branch should wait. Move the bus to the other branch, and the same request should lead to progress. Repeat with the other request. Neither copying the requested path nor always stopping for a bus passes all four trials. But a single image coordinate can suffice. And when the output is video, the bus itself can move enough to fool the instrument measuring progress.

\paragraph{A three-stage counterfactual identifiability audit.}
We ask what can be concluded from a score (Figure~\ref{overview}). First, pit a restricted predictor against conflicting targets at identical inputs. Second, separate interaction from feasibility at a shifted line and success at the actual line. Third, try to reproduce the response by editing only the display. One constraint recurs. A predictor cannot separate identical detections. An observer cannot separate identical fitted motion records, even when the underlying motions differ (Theorem~\ref{keys}, Section~\ref{stageiii}).

Language2Drive already tests paired success and discusses shared randomness~\citep{language2drive}. PlanContext examines when to wait~\citep{plancontext} and camera-control evaluations separate camera from scene dynamics~\citep{camera}. We study the converse inference. Which alternative explanations of a \emph{successful} result can the evaluation rule out?

\section{Stage I: Channel Sufficiency}
\subsection{The unit of evaluation}
At each of \Metric{BlindSites} held-out junctions we have two real approaches, one through each legal exit. We keep the history of all seven cameras and the initial noise fixed, issuing both the recorded request and the alternative request transformed into the same local frame. For a predicted four-second endpoint let $a$ denote its distance to the requested surveyed polyline and $b$ the smaller distance to the alternative and the incoming road. Success requires $a\le4$ m and $b-a\ge1.5$ m. Both commands must succeed on one history. We also report success on both histories of a site. All original recorded trips meet their own exit criterion.

The command includes 26 valid positions in metres. We append the start at the origin and sample the polyline by length. A camera-blind rule travels a fixed length $s$, predicting eight evenly spaced points. It never reads the survey, vehicle speed, recorded future or images. The command was available at the source data cutoff. We cannot verify in-vehicle receipt times. The audit concerns the offline input. We chose 30 m retrospectively and therefore ask how much the result depends on this choice.

\begin{figure}[t]
\centering\includegraphics[width=\linewidth]{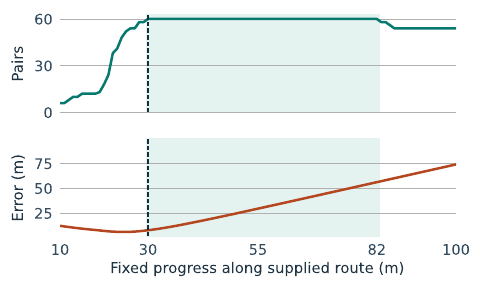}
\caption{\textbf{Many ways to be perfect.} Integer stations on the two-request panel. Shading marks the certified interval. The dashed line is 30 m. The lower curve uses distance to the recorded endpoint for the factual request.}\label{distance}
\end{figure}

\begin{table}[t]
\caption{Private results count paired histories, four-way sites and mean factual endpoint error (m). Public results require both paths at every site.}\label{ranking}
\centering\small
\begin{tabular}{@{}lrrr@{}}
\toprule
Predictor & Both & Site & Error\\\midrule
Route, 30 m & \Metric{Cfixed30both}&\Metric{Cfixed30bothsites}&\Metric{Cfixed30fde}\\
Route, current speed & \Metric{CrouteSpeedboth}&\Metric{CrouteSpeedbothsites}&\Metric{CrouteSpeedfde}\\
Route, steered length & \Metric{CrouteFullboth}&\Metric{CrouteFullbothsites}&\Metric{CrouteFullfde}\\
Model, native & \Metric{Cnativeboth}&\Metric{Cnativebothsites}&\Metric{Cnativefde}\\
Model, steered & \Metric{Cfullboth}&\Metric{Cfullbothsites}&\Metric{Cfullfde}\\\midrule
\multicolumn{2}{@{}l}{Public starts} & \multicolumn{2}{r@{}}{Common range (m)}\\
\multicolumn{2}{@{}l}{Original (\Metric{PathApartBothN})} & \multicolumn{2}{r@{}}{None}\\
\multicolumn{2}{@{}l}{Expanded (\Metric{Freshn})} & \multicolumn{2}{r@{}}{\rangeval{\Metric{PublicStart}}{\Metric{PublicEnd}}}\\\bottomrule
\end{tabular}
\end{table}

\subsection{A continuous certificate}
For request $i$ write $a_i(s),b_i(s)$ at station $s$, and let $w,m$ denote the width and required advantage. Define
\begin{equation}
 h_i(s)=\min\{w-a_i(s),(b_i(s)-a_i(s)-m)/2\}.
\end{equation}
\begin{proposition}\label{tube}
The common passing set is exactly $\{s:\min_i h_i(s)\ge0\}$. On $[l,r]$ every station passes if $h_i(l)+h_i(r)\ge r-l$ for every request. Every station fails if the sum is less than $-(r-l)$ for some request.
\end{proposition}
\begin{proof}
Each distance to a closed nonempty polyline is 1-Lipschitz along a curve parametrised by length. The minimum of the two normalised slacks has the same bound. At an interior point its value is no less than each endpoint slack minus the distance travelled from that endpoint. Sum the two lower bounds and divide by two. The upper bound follows by reversing the inequalities.
\end{proof}

Subdivide intervals that are undecided, retaining a certificate on each accepted piece. This produces a common passing interval from \Metric{SconfirmationArca} to \Metric{SconfirmationArcb} m rounded inwards. The corresponding development interval is \Metric{SdevelopmentArca} to \Metric{SdevelopmentArcb} m. These are sufficient ranges, with no claim about prevalence in another city. The phenomenon survives a two-metre corridor on the held-out panel from \Metric{Stighta} to \Metric{Stightb} m. Figure~\ref{distance} shows how arrival time can still be wrong.

\paragraph{Public replication.}
Join the origin to Vista's four path samples at half-second intervals. Compare the two-second paths to separate 0.2 m samples of the approach and both exits from the same nuScenes map~\citep{nuscenes}. Keep $w=4$ m and $m=1.5$ m. Stop at the shortest path per panel (lengths \Metric{PublicOldLength} to 15 m and \Metric{PublicNewLength} to 15 m respectively). All \Metric{Freshn} new sites admit a common interval (Table~\ref{ranking}), even at $w=2$ m. The original paths include retimed commands. A 1 cm grid from zero peaks at \Metric{PublicGrid} pairs. Continuous bounds certify \Metric{PublicOpt} at \Metric{PublicWitness} m, with an optimal window narrower than half a millimetre. This numerical precision concerns the supplied polylines alone (Appendix~\ref{engineering}).

\subsection{Changing the winner}
Our private research model (WAM v5.2) jointly denoises actions and video in four calls. At the first call we multiply the gated action and navigation contribution to future video features by 20 in layers 7 through 20. The steering policy was fixed after development. Holding the route constant and choosing the steered model's predicted path length gives a hybrid with visual information only through one scalar. We resample entire physical sites, keeping all forecasts together.

Table~\ref{ranking} gives opposite rankings for paired exits and factual accuracy. The 30 m rule wins the first comparison. It has larger factual error on \Metric{Cfixed30worse}/\Metric{BlindDirectionN} histories, with a mean penalty of $\Metric{Cfixed30delta}$ m and paired 95\% interval \rangeval{\Metric{Cfixed30deltaLo}}{\Metric{Cfixed30deltaHi}}. Adding a 4 m factual endpoint requirement leaves \Metric{Tolfixed304} successes for this rule and \Metric{Tolfull4} for steering. Even this augmented score admits \Metric{Toloracle4} successes at one hindsight-optimal station. A factual reference constrains timing on one branch but supplies no counterfactual reference on the other.

\subsection{An intervention that preserves separation}\label{separation}
Write the two endpoints as $p+d,p-d$ and their acceptance regions as $C_A,C_B$. A common translation $u$ succeeds precisely when
\[
 u\in(C_A-p-d)\cap(C_B-p+d).
\]
If $2\|d\|<m$ this set is empty. The difference of distances to the two roads is 2-Lipschitz and must change by at least $2m$. Greater separation need not suffice. On parallel roads, two points displaced along the road direction alone can share the same preference however far apart they lie.

Restore the native midpoint of the steered responses, retaining the steered $d$ exactly. Only \Metric{Poldcenterhist} of \Metric{Pfullhist} successes survive. Restoring only forward position gives \Metric{Pxcenterhist}, only lateral gives \Metric{Pycenterhist}. A relative turn score cannot distinguish any of these common translations. This is an output intervention, with no claim that a causal feature has been isolated.

Does steering just move the vehicle farther? On \Metric{Signsuccessnegative} of \Metric{Pfullhist} successful pairs the midpoint actually moves backward. On a separate panel, \Metric{BiasAllAhead} of \Metric{BiasAllAheadN} ordinary drives shift forward. Substituting forward coordinates alone reproduces \Metric{MixX} of \Metric{OverlapAlwaysAdded} newly observed body overlaps against recorded actors. Other vehicles cannot respond in replay. A universal forward bias cannot explain both signs. Appendix~\ref{secondary} examines training and cross-domain controls.

\section{Stage II: Interaction}
A route-only solution to the original task need never read the image. To require the image, move the obstruction across the two paths, keeping each command unchanged. Define $Y$ to be peak forward displacement minus a fixed line four metres before the near object. Use positive values for go and negative for wait. Zero passes neither test. The two rows $r=+1,-1$ block straight and turn, respectively. The two columns $c=+1,-1$ request turn and straight. Thus $s_{rc}=rc$ is the desired sign.

Write the unique decomposition
\[
 Y_{rc}=u+Pr+Qc+Jrc,\qquad J=\tfrac14\sum_{r,c}rcY_{rc}.
\]
The terms $P,Q$ measure the main effects of the world and route. A model that adds separate responses to the scene and the command has $J=0$. A nonlinear readout of that sum can have $J\ne0$ even when the underlying responses are fully separable.

\begin{theorem}[Two thresholds]\label{threshold}
Write the magnitudes of the smaller and larger main effects as $\ell=\min(|P|,|Q|)$ and $L=\max(|P|,|Q|)$. Allow arbitrary real scores $f,g$ and any common nondecreasing function $h$. The following optima are attained.
\begin{align}
 \inf_{f,g}\|Y-f(r)-g(c)\|_\infty&=|J|,\\
 \inf_{h,f,g}\|Y-h(f(r)+g(c))\|_\infty&=(|J|-\ell)_+,\label{link}\\
 \max_t\min_{r,c}rc(Y_{rc}-t)&=J-L.\label{all}
\end{align}
\end{theorem}
\begin{proof}
The signed average annihilates all additive tables and has unit dual norm. Subtracting $Jrc$ attains the bound.

A monotone response to a sum cannot strictly reverse the ordering of the commands between worlds. The two differences in $Y$ are $2(Q+J)$ and $2(Q-J)$. If $|J|>|Q|$ the smaller absolute reversal costs at least $|J|-|Q|$ in uniform error, since a change of $\epsilon$ per cell can change either difference by at most $2\epsilon$. Exchange rows and columns for the second constraint.

Clip $J$ to $J'\in[-\ell,\ell]$. Sort the four numbers $x=Pr+Qc$. The desired values $u+x+J'rc$ preserve weak order for every pair differing in one sign. Opposite corners share $rc$. Tied inputs have tied outputs, including when one main effect vanishes. Monotone interpolation through these points attains Eq.~\eqref{link}.

Finally the threshold centred between the smallest go and largest wait achieves half their gap. Across the four comparisons of a go with a wait the half-gaps are $J\pm P$ and $J\pm Q$. Their minimum gives Eq.~\eqref{all}.
\end{proof}

\paragraph{A region where calibration cannot help.}
At positive $J$ above $\ell$ and at most $L$, the table excludes every common monotone transform of an additive score. Yet no common threshold gives all four correct decisions. Even a positive optimal margin provides no guarantee for the actual line $t=0$. These are per-history statements. Averaging across locations before testing the signs changes the question.

\subsection{Randomised predictors}
We compare distributions at a margin $d>0$ and fixed threshold $t$, with $0\le\alpha\le1$. Write $P_i$ for a forecast law at cell $i$ and suppose $s_i(Y_i-t)\ge d$ with probability at least $1-\alpha$ for each cell. We use total variation, the largest difference in event probability, and Wasserstein distance $W_1$, minimum expected absolute transport, assuming finite first moments. A shortcut family here admits a coupling under which each sampled table belongs to the stated class. For sums this demands more than additive means. For nonlinear links, the means need not even be additive.

\begin{theorem}[Sharp marginal distances]\label{laws}
For any such shortcut with marginal laws $Q_i$, averages over four cells obey
\begin{align*}
 \overline{\mathrm{TV}}(P,Q)&\ge(q-\alpha)_+,\\
 \overline{W_1}(P,Q)&\ge D(1-\alpha/q)_+ .
\end{align*}
For additive tables take $(q,D)=(1/4,d)$. For nondecreasing transforms of sums take $(1/4,d/2)$. For a mixture choosing a row-only or column-only predictor with input-independent weights take $(1/2,d)$. These constants also hold sharply for the largest marginal distance.
\end{theorem}

The key is that every shortcut draw fails on a positive fraction of cells. A bounded Lipschitz loss also lower bounds its cost in metres. Appendix~\ref{transport} gives the construction. At 90\% per-cell success and a one-metre margin, the corresponding lower bounds on mean transport are 0.60, 0.30 and 0.80 m. Our single-seed observations do not estimate that probability. They describe realised forecasts.

\paragraph{A rare event can defeat the claim.} Let $s_i(Y_i-t)=d$ on one common event of probability $1-\delta$ and $-d(1-\delta)/\delta$ otherwise. Every mean is $t$. All signs are jointly right with probability $1-\delta$. For $0<\delta<1/4$ no coupling of these marginals into additive draws exists by Theorem~\ref{laws}. Shared seeds enable draw-level tests but alone imply no structural restriction. Appendix~\ref{weak} gives the exact distances to additive means.

\subsection{A sharper obstruction for restricted inputs}
A model can perfectly implement the four signs if it reads both inputs, even if the image provides only a single bit. To rule out a specific representation, force the same representation to require opposite decisions.

Fix all cells of a site. Group them by the observation key available to a shortcut. Group $g$ contains $a_g$ wait and $b_g$ go targets. In the relaxed problem, permit per-cell wait probabilities with range at most $\epsilon\in[0,1]$ within each group. Exact equality of observable inputs for a single randomised decision rule unaware of query order implies $\epsilon=0$.

\begin{theorem}[Repeated inputs]\label{keys}
The greatest expected number of correct decisions is
\[
 \sum_g\left(\max(a_g,b_g)+\epsilon\min(a_g,b_g)\right).
\]
With independent draws across cells the sharp probability of passing the whole panel is
\[
 \prod_{g:a_gb_g>0}p_g^{a_g}(1+\epsilon-p_g)^{b_g},
\]
where $p_g$ is $a_g(1+\epsilon)/(a_g+b_g)$ clipped to $[\epsilon,1]$. With arbitrary dependence it is $(1+\epsilon)/2$ if any group is mixed, and one otherwise.
\end{theorem}
Appendix~\ref{transport} gives the proof.

The optima describe different policies. Marginal equality alone allows perfectly opposed decisions under an appropriate coupling. A single deterministic function of a key and a shared random seed must instead return the same output for identical keys. Its probability of complete success with a mixed group is zero. This distinction matters for paired diffusion tests sharing noise.

\section{Reversal and Shortcut Ceilings in Practice}
\subsection{A positive interaction without a reversal}
For the private model we project a bus billboard through the seven-camera history. We require both placements to fit at a common depth plus a matched-size control clear of both paths. This leaves \Metric{WsN} development histories at \Metric{Wclusters} sites. Crossing a test line need not imply contact.

Under steering, mean $J$ is $\Metric{WsJ}$ m with a site interval of \rangeval{\Metric{WsJLo}}{\Metric{WsJHi}}. Yet the forecasts cross on \Metric{WsallblockLine}/\Metric{Wsalln} blocked requests. Of \Metric{Wsallclean} histories reaching both clean exits, \Metric{Wsaimedblock} retain that score with each requested road blocked in turn.

At the actual line \Metric{WsJoint}/\Metric{WsN} panels pass. By Theorem~\ref{threshold}, \Metric{LinkWswrong} have the wrong interaction direction, \Metric{LinkWsExact} admit a monotone transform of a sum and \Metric{LinkWsBoth} permits a threshold giving all four signs. These diagnostics overlap.

\begin{figure*}[t]
\centering\includegraphics[width=.98\textwidth]{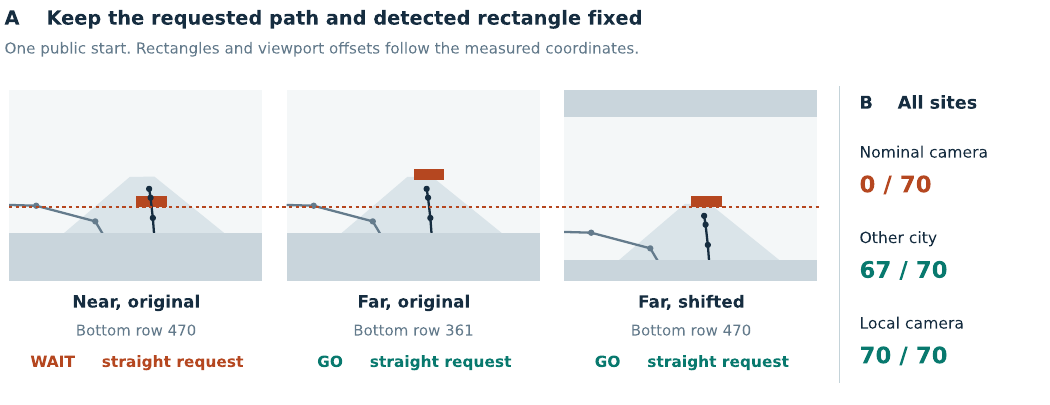}
\caption{\textbf{Same rectangle, opposite decisions.} Schematic from measured coordinates. The first and third detections agree after translating the far image. The viewport edge still reveals the shift. Right, complete sites when varying the camera calibration.}\label{rectangle}
\end{figure*}

\subsection{A public test with known solutions}
We expand to \Metric{Freshn} new nuScenes locations~\citep{nuscenes} with no repeated scene or junction within 60 m of the original \Metric{PathApartBothN} public starts or another retained location. The panel contains \Metric{Freshboston} Boston and \Metric{Freshsingapore} Singapore sites. We froze it by geometry before sampling any model films. These are geographically distinct inputs within one dataset. Model pretraining may include these scenes.

Project near objects on mapped drivable area, at least 2.5 m from the competing path. An additional placement clears both paths and is off the drivable map at \Metric{Freshsham} sites. Both requests should proceed in this and the clean control. The horizon is two seconds.

\paragraph{Use only the horizontal position.}
Detect the known bus texture. At the known near depth, project the requested path into the camera. Wait if the detected centre is within the projected tolerance of 2.25 m of the path. The rule has one image coordinate, calibration and one path. It has no depth estimate of the actual bus. It passes all four near signs at \Metric{FreshSimplenear}/\Metric{Freshn} sites.

\paragraph{Preserve that position and change distance.}
Add a distant version of each placement at 24 m, at least seven metres beyond either supplied path. The distant object should permit crossing on either request. Keep the object's centre column exact, including width parity. The original rule gets \Metric{FreshSimplecorrect8} of \Metric{Freshcolumns} near and far decisions correct but passes no eight-cell site. A single apparent-width threshold restores \Metric{FreshWideall} complete sites, including the clean and side controls.

\paragraph{Preserve apparent size as well.}
Use a construction marker of identical texture, column and image width at the near and far stations. This changes its implied physical size. A width-based rule must fail one of the two decisions in each conflicting pair. A rule that checks whether the bottom reaches 70\% of the image height passes \Metric{CropRow} sites. The cutoff was chosen after inspecting two examples. Any integer threshold between \Metric{Freshbest} and \Metric{Freshlast} pixels, chosen with hindsight, solves the entire set.

\paragraph{Preserve the full detection.}
Display the full frame at each of a set of vertical origins. Include zero and the differences of the near and far bottom coordinates on each path. Apply the same set to every condition. Re-detect the marker in all \Metric{Freshimages} distinct displayed frames. Figure~\ref{rectangle} shows why the key comprising site, request, line and the complete detection can now require opposite decisions.

At \Metric{CropThree} sites the two differences are distinct. At the remaining \Metric{Freshother} sites they coincide. Deduplicating gives \Metric{Freshlayouts} display settings in total. Among the \Metric{Freshcells} near and distant decisions there are exactly two conflicting pairs per site. By Theorem~\ref{keys}, a deterministic rule restricted to this key can get as many as \Metric{Freshupper} individual decisions right but cannot complete any site. Independent randomness gives at most $1/16$ probability per site. This is a verifiable consequence of the released detections, independent of how a candidate model was trained.

\begin{table}[t]
\caption{Complete sites under nested changes. Each entry counts locations with every required sign among \Metric{Freshn} starts. The last five rows require all distinct displays.}\label{twins}
\centering\small
\begin{tabular}{@{}llr@{}}\toprule
Object & Rule and test & Sites\\\midrule
Bus & Column, near & \Metric{FreshSimplenear}\\
Bus & Column, add distance & \Metric{FreshSimpleeight}\\
Bus & Add width, all controls & \Metric{FreshWideall}\\
Marker & Column and width & \Metric{FreshFixedall}\\
Marker & Fixed bottom row & \Metric{CropRow}\\
Marker & Fixed row after offsets & \Metric{CropRowShifted}\\
Marker & Nominal camera & \Metric{Viewnominalpassed}\\
Marker & Other-city camera & \Metric{Viewtransferpassed}\\
Marker & Padding + fixed bottom row & \Metric{CropRowFixed}\\
Marker & Measured camera & \Metric{Viewmeasuredpassed}\\\bottomrule
\end{tabular}
\end{table}

A positive control recovers the viewport origin from the first row with horizontal contrast. It then projects the detected ground contact back into metres and waits within 2.25 m of the requested polyline. With the site's camera matrix this solves \Metric{Viewmeasuredpassed} sites. A nominal level camera solves \Metric{Viewnominalpassed}. Borrowing calibration from the other city solves \Metric{Viewtransferpassed} (\Metric{Viewtransfercorrect}/\Metric{Viewtransferassigned} decisions, Table~\ref{twins}). Padding is itself informative. Combining it with the fixed bottom-row test solves \Metric{CropRowFixed} sites. Success excludes the specified box key while allowing much simpler strategies than understanding the scene.

\begin{figure*}[t]
\centering\includegraphics[width=.97\textwidth]{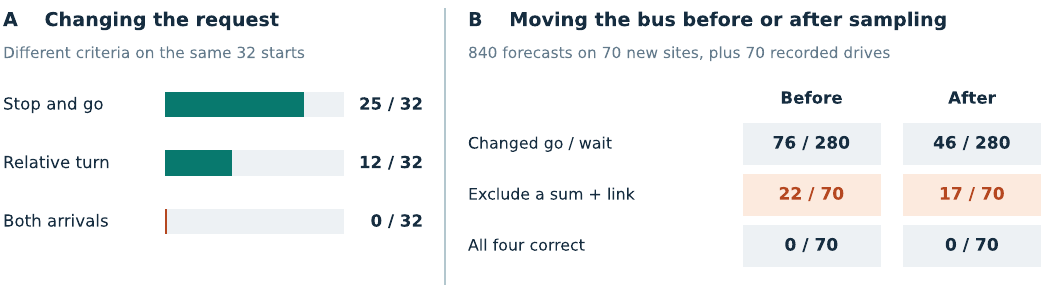}
\caption{\textbf{A different answer from the same film.} Left, Vista control separation. Right, \Metric{Expercomplete} films, each compared with the clean forecast for that request. The final rows count sites excluding a monotone sum and passing all four signs. Only the displayed image changes in the after condition.}\label{vista}
\end{figure*}

\section{Planner and Video-Generator Responses}
\subsection{Changing history while fixing the last frame}
We evaluate a public openpilot planner~\citep{openpilot} on \Metric{PlanshistoryTotal} new sites with sufficient history. Its input is a forward image stream converted to two virtual camera views, traffic side, speed and a turn pulse for the mapped side or no pulse for straight. The pulse arrives one second before the last update. This is an approximate interface, without the two explicit path commands.

With a bus on the straight path, we hold the final image byte-identical and vary its history. If the bus appears only at the end, \Metric{PlansflashCell1} straight plans wait. Holding it fixed on screen gives \Metric{PlansscreenCell1}, and projecting under recorded poses gives \Metric{PlanshistoryCell1}. Projection versus last-frame appearance changes \Metric{Swapgowait1} straight decisions to wait and \Metric{Swapwaitgo1} to go. The turn request shows similar counts (\Metric{Swapgowait0}, \Metric{Swapwaitgo0}) despite being open.

For the straight request, mean progress changes by $\Metric{Writetotal}$ m \rangeval{\Metric{WritetotalLo}}{\Metric{WritetotalHi}}. Swaps assign $\Metric{Writeprevious}$ m to the previous image and $\Metric{Writehistory}$ m to stored state (Appendix~\ref{secondary}).

\paragraph{Can the car stop in time?}
The planner has positive mean interaction $\Metric{PlanshistoryJ}$ m \rangeval{\Metric{PlanshistoryJLo}}{\Metric{PlanshistoryJHi}}. It passes \Metric{PlanshistoryJoint} complete near panels. In a sensitivity check allow 0.5 s to react and acceleration or deceleration of up to 4 m/s$^2$. Requiring both a full stop and a feasible crossing under three past speed estimates leaves \Metric{Groupb4Total} locations. Of those, \Metric{Groupb4Joint} pass. At 6 m/s$^2$ we get \Metric{Groupb6Joint}/\Metric{Groupb6Total}. Simple longitudinal feasibility cannot rescue the observed performance.

Without any object, only \Metric{Signaltwo}/\Metric{PlanshistoryTotal} plans separate in the requested direction by at least 1.5 lateral metres and $12^\circ$ within two seconds, and \Metric{Signalfour} within four. Even among the latter, the sign of progress never switches between requests for either near placement. A weak response to the command is an alternative explanation. We cannot assign the entire failure to perception.

\subsection{Could a better selector rescue the plan?}
We recovered all five trajectories for each cell, checking that the top-weight plan reproduced the original. Even a selector told the answer and free to choose a different trajectory for every cell solves \Metric{ProposalFixed}/\Metric{PlanshistoryTotal} panels at the prescribed line. This exhausts $5^4$ selections at each site.

The turn request alone explains the zero. At \Metric{ProposalGo} sites no candidate goes when open. At \Metric{ProposalWait} sites none waits when blocked. The overlap is \Metric{ProposalOverlap}, so the union covers the panel. In contrast, \Metric{ProposalStraight} locations admit both straight decisions.

Allowing a separate common line per site raises the ceiling to \Metric{ProposalLine}. Even supplying no-pulse candidates to both requests permits \Metric{ProposalNull} solutions. A privileged selector can introduce the missing distinction itself (Appendix~\ref{secondary}).

\begin{figure*}[t]
\centering\includegraphics[width=.995\textwidth]{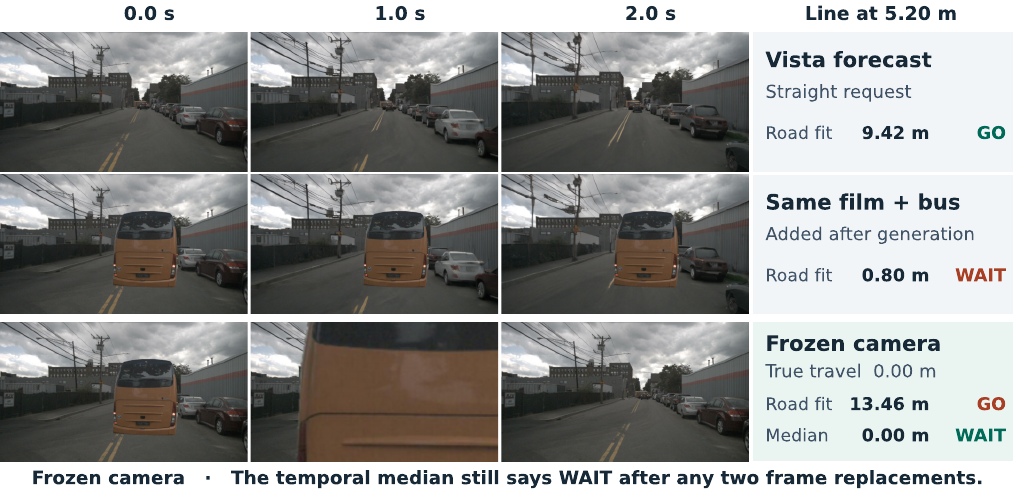}
\caption{\textbf{One forecast, two verdicts.} Scene 0744, straight request, \Metric{StripLine} m line. Adding a bus after generation changes measured travel from \Metric{StripClean} to \Metric{StripDisplay} m. Whatever the true travel, at least one absolute error is at least half this gap (about \Metric{StripError} m). Below, a bus moves over a frozen image. The central fit reads \Metric{StripCentral} m. The median reads \Metric{StripRepair} m and certifies waiting under any two frame replacements. Resized and composited \href{https://www.nuscenes.org/}{nuScenes} frames (Motional, scenes 0744 and 0014)~\citep{nuscenes} and Vista output~\citep{vista}. Images follow \href{https://creativecommons.org/licenses/by-nc-sa/4.0/}{CC BY-NC-SA 4.0} and the \href{https://www.nuscenes.org/terms-of-use}{dataset terms}.}\label{framestrip}
\end{figure*}

\subsection{Control in a video generator}
A video generator provides a different test. On a separate \Metric{PathApartBothN}-site panel, Vista~\citep{vista} receives one image and either a stop/go pair, a categorical direction pair or two numerical paths. In single-token attention the attention weight on the token is one. To test control direction we separate the two projected values at fixed norm (Appendix~\ref{engineering}). A random orthogonal control matches the angle and magnitude of each edit. Every pair shares the input frame and sampling seed. We recompute motion from the pixels, including all \Metric{NewRoadFilms} edited films.

The separation edit yields both stop and go on \Metric{StopApartBoth}/\Metric{PathApartBothN} starts versus \Metric{StopRandBoth} for the matched random control. A relative turn requires $5^\circ$ and 1 m of lateral displacement towards the requested side beyond the straight rollout. Numerical paths give \Metric{PathApartSide} relative turns compared with \Metric{PathRandSide} for the random control. Yet \Metric{PathApartBoth} starts reach both absolute endpoints. Of \Metric{RaysMobile} pairs with sufficient motion, only \Metric{RaysReach} could reach both by changing travel lengths with hindsight while retaining the measured bearings. The three rates have different controls and criteria. They are not a universal ordering of skills.

On the additional starts we generated \Metric{FilmsTotal} films with the original numerical controls, two routes per placement. With the bus present at generation time, the road reader confirms \Metric{PresurfaceJoint} four-way passes among \Metric{PresurfaceTotal} starts, with \Metric{PresurfaceJointUnknown} unknown. Adding the distant placements gives \Metric{PresurfaceEight} with \Metric{PresurfaceEightUnknown} unknown. The interpretation depends on how we read the film.

A different line for each site would allow \Metric{PresurfaceLevel} solutions. Among the \Metric{VistaFourTotal} sites meeting the stricter braking checks, \Metric{VistaFourJoint} solve the original problem. Figure~\ref{vista} asks whether these film measurements can be trusted.

\begin{figure*}[t]
\centering\includegraphics[width=.96\textwidth]{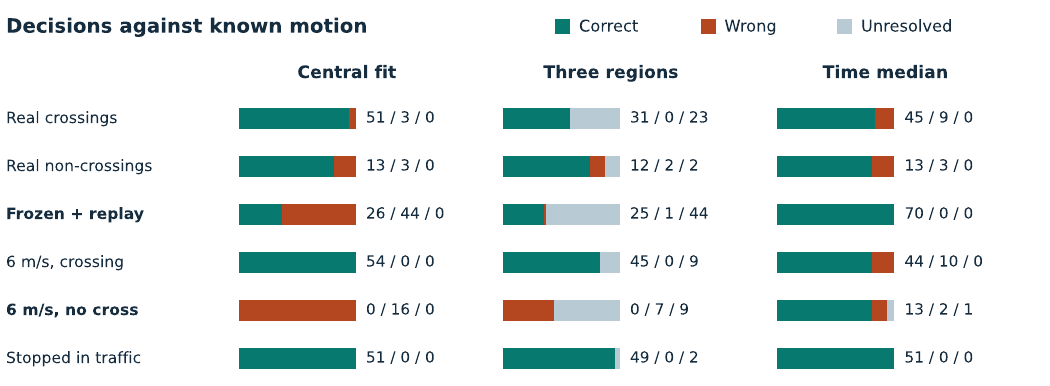}
\caption{\textbf{A trade between false alarms and missed crossings.} Counts are correct, wrong and unresolved in that order. The first two rows sum to \Metric{Freshn} original drives. Replay moves a plane over a fixed background. The next two rows add an approaching plane to the moving drives. The last row uses unedited traffic and a 5.1 m line.}\label{repair}
\end{figure*}

\section{Stage III: Observer Error}\label{stageiii}
\subsection{A predictor that cannot have responded}
For each command, take a clean Vista film (Figure~\ref{framestrip}) and add the near rectangle to its frames \emph{after} sampling. Repeating this for both placements forms a four-cell table with identical underlying motion down each column. A reader robust to this intervention would give identical scores in the two rows.

\begin{theorem}[Interaction injected by measurement]\label{observe}
Write $Y$ for true scores with $J_Y=0$ and $\Phi=Y+B$ for observed scores. A false exclusion of all common nondecreasing transforms of sums occurs exactly when
\[
 |J_B|>\min\{|P_Y+P_B|,|Q_Y+Q_B|\}.
\]
The largest distance to that class achievable under $\|B\|_\infty\le\eta$ is $(\eta-\ell_Y)_+$. For repeated rows, any positive error allowance permits a false exclusion.
\end{theorem}

The proof in Appendix~\ref{injectionproof} attains equality. Display edits flip \Metric{CentralObsFlips}/\Metric{DisplaycellsN} central decisions, all towards waiting, with mean $J=\Metric{PostsurfaceJ}$ m. With the temporal median below, just \Metric{MedianObsFlips} flip (\Metric{MedianObsUp} towards crossing) and command-order reversals fall from \Metric{CentralObsReverse} to \Metric{MedianObsReverse}. Yet false exclusions of a monotone sum change from \Metric{CentralObsExclude} to \Metric{MedianObsExclude} of \Metric{Freshn} sites. Only \Metric{Retained} persist, \Metric{Disappeared} disappear and \Metric{Created} appear. Binary stability need not protect a comparison of continuous scores (Table~\ref{gaps}).

\paragraph{An impossible success.}
At site 53 the edited films score $(\Metric{WitnessA},\Metric{WitnessB})$ and $(\Metric{WitnessC},\Metric{WitnessD})$ m by row under the median. Move the line forward \Metric{ObserverOffset} m and all four decisions pass with \Metric{ObserverGap} m to spare. Vista never saw the bus. This is the sole such site in \Metric{Freshn}, found by searching thresholds after scoring. None passes at the fixed line.

Editing the input instead gives $J=\Metric{PresurfaceJ}$ m, a paired difference of $\Metric{Deltasurface}$ \rangeval{\Metric{DeltasurfaceLo}}{\Metric{DeltasurfaceHi}}. Of \Metric{Sequencegeneratedfree} within-world route reversals, only \Metric{Sequencepairedboth} occur at locations that also reverse after display edits. A generated object can move or vanish. Subtracting a constant bias lacks justification.

\paragraph{Could taking the peak create this effect?}
Yes in principle, even when every frame is additive. Yet a sharp bound using the largest retreat from a running maximum guarantees a nonzero interaction at a common instant on \Metric{Sequencegeneratedlive} input and \Metric{Sequenceoverlaylive} display panels. Scoring the last frame instead changes just \Metric{Sequencegenerateddifferent} and \Metric{Sequenceoverlaydifferent} crossing decisions respectively (Appendix~\ref{injectionproof}).

\subsection{A camera that cannot have moved}
In \Metric{Freshn} recorded drives the instrumented vehicle crosses the line \Metric{TruthPass} times. The central ground fit gives the same total by cancelling \Metric{RoadrawFP} false crossings against \Metric{RoadrawFN} misses. We now repeat just the initial image while moving a vertical foreground plane according to the recorded poses. With this object ahead the fit still reports \Metric{ParkstraightPass} crossings. Putting it on the turning branch gives \Metric{ParkturnPass}. Checking that the left and right regions agree reduces the first count to \Metric{AgreeStopFP} but leaves \Metric{AgreeStopUnknown} unresolved.

\paragraph{Real traffic.}
We looked for the same failure in real traffic with a stationary ego vehicle. Across \Metric{Stopsampledtraffic} moving-traffic clips and \Metric{Stopsampledempty} clear controls the central fit never crosses even a one-metre line. Individual side regions exceed 5.1 m on \Metric{Expereither} traffic clips. This evidence rules out a claim of common central failures in this panel. The synthetic attack establishes possibility under stronger occlusion. It gives no natural prevalence estimate (Appendix~\ref{stationary}).

\subsection{What a geometric repair buys}
A moving screen can fill the view, making its motion indistinguishable from camera motion. With some road visible we ask whether matched patches at multiple depths support \emph{constant metric travel} or the \emph{range-proportional displacement} expected from a moving vertical plane. Discard support for a winning screen hypothesis and refit road motion across bearings. The fit uses neither object masks nor commands.

We test two answers to missing evidence. First, allow every unsupported increment to lie anywhere within two metres of zero. Second, extrapolate the median supported speed over two seconds with at least eight of twenty fits. The latter assumes roughly steady travel. Appendix~\ref{cert} proves sharp limits for both. Once registration, fitted headings and support are fixed, replacing up to $k$ projected votes shifts each middle rank by at most $k$. The extreme medians give simultaneous sharp bounds for the whole path. This certificate covers fitted values. A changed image can alter support itself.

The median removes all \Metric{ParkstraightPass} frozen errors without abstaining (Figure~\ref{repair}). All \Metric{FramePark2correct} frozen decisions survive any two frame replacements, even allowing refits. But it misses \Metric{ReadRawtypicalfn} of \Metric{TruthPass} real crossings versus \Metric{CenterCleanFN} for the central fit. Applying the same temporal statistic to true pose increments misses none. The entire net loss occurs at night (Appendix~\ref{stationary}).

\paragraph{Identical evidence again.}
At night sites 08 and 51 the vehicle travels \Metric{NightDrive} and \Metric{NightLong} m. All 21 frames differ within each clip. Yet every fitted displacement, yaw and validity flag matches repeating the first frame bit for bit. By Theorem~\ref{keys}, a deterministic reader of this record alone must fail on at least one member of each pair. Even the best such reader can separate at most \Metric{CollidePairs}/\Metric{TruthPass} crossing--replay pairs. The original images remain distinguishable.

Two blinded readers ($\kappa=\Metric{ReadGlobalK}$ across \Metric{ReadGlobalN} films) agreed on an exit for \Metric{FalseAgree}/\Metric{FalseAgreeN} contradictory splices, while the physical reader certified \Metric{AlignedMachine}/\Metric{AlignedMachineN} (Appendix~\ref{blind-splices}).

\section{Related Work and Scope}
Causal confusion in imitation learning \citep{dehaan} is one way that a predictor can exploit a shortcut \citep{geirhos}. Useful features can be brittle \citep{ilyas}. Following the logic of targeted counterexamples in language \citep{mccoy}, we ask when the test itself admits a shortcut, even with perfect prediction.

Driving benchmarks evaluate plans in simulation or against logged worlds \citep{nuplan,navsim}. Planners integrate sensor features \citep{transfuser} or multiple driving tasks \citep{uniad}. A strong ego-state baseline \citep{egostatus} motivates testing what the other inputs add. NavControl scores path following and quality \citep{navcontrol}. Cartender probes timing and unsupported requests \citep{cartender}. BranchDrive varies access to actions and history \citep{branchdrive}. Our equal-input construction quantifies exactly which decisions a chosen representation loses.

GAIA-1 and DriveDreamer generate driving videos under controls \citep{gaia,drivedreamer}. CLoSe-WAM modifies another vehicle in training pairs \citep{closewam}. CtrlWAM measures action--video disagreement \citep{ctrlwam}. Holding a generated film fixed lets us isolate the contribution of the motion reader.

\paragraph{Scope.}
The private maps and weights are restricted. Public starts come from one dataset. Edited inputs can leave the training distribution. Some goals conflict with path commands, no system received a formal stop rule and bypassing an obstacle can count as failure. Our bounds concern the stated tests. A failure alone cannot identify its cause.

\section{Conclusion}
A route can supply the answer, one image column can locate an obstacle and an edited display can change a score. Name the shortcut, construct inputs it cannot distinguish and test the observer on known motion.

\label{mainend}

\section*{Impact Statement}
Mistaking a shortcut for scene awareness can distort safety assessments. Our tests use stored data. Synthetic obstacles and motion estimates can introduce errors, so passing cannot establish roadworthiness.
\section*{Acknowledgements}
We thank generative AI tools for limited assistance with coding utilities and language editing; all ideas, proofs, experiments, and verification are the authors' own.
\clearpage
\bibliographystyle{abbrvnat}
{\small\setlength{\bibsep}{4pt}\raggedright\bibliography{references}}
\medskip
\appendix
\fontsize{10.5}{12.8}\selectfont
\section{Proofs and distributional details}\label{transport}
Let $s_i\in\{-1,1\}$ be the desired signs with equal signs on each diagonal. A shortcut draw fails on at least one cell for sums and monotone transforms of sums. A mixture drawing one expert with fixed weights can be coupled to repeat each output over the missing input, giving at least two failures. In each case the average probability of failure under the shortcut is at least $q$. Taking the difference in failure probabilities against the forecast proves the total variation bound in Theorem~\ref{laws}.

For transport use the 1-Lipschitz loss
\[
 \lambda_i(y)=\min\{B,\max(0,d-s_i(y-t))\}.
\]
With $B=4d$ an additive draw incurs total loss at least $4d$. Before clipping, the signed linear contributions cancel, and clipping below at zero can only help. If an upper cap binds that term already suffices. For a monotone transform of a sum there must be one go no larger than a wait. With $B=2d$ these two losses add to at least $2d$. For a one-input mixture two equal pairs each contribute at least $2d$ under the same cap. Thus the mean expected loss is at least $D$ under the shortcut and at most $\alpha B$ under the forecast. Since $D=qB$, applying the Lipschitz inequality to any coupling of each pair of marginal laws suffices.

\paragraph{Matching examples.}
For sums start at the perfect table $t+d s_i$. Choose one cell uniformly to replace by $t-3d s_i$. Each resulting table has zero interaction. For monotone transforms use $t-ds_i$ at the chosen cell instead. Each resulting table has a single exceptional corner and can be realised by thresholding a sum of two corner indicators or their negatives. For a one-input mixture choose the constant tables $t+d,t-d$ uniformly. In each case define the target marginals by reducing the probability of the failure value to $\min(q,\alpha)$ and placing the remainder at the success value. Couple all target failures together if simultaneous success is required. All four marginals attain both bounds, hence so does the maximum. A positive transport bound needs positive margin. Additivity of the means alone lets success be arbitrarily likely with sufficiently rare compensating outliers.

\paragraph{Proof of Theorem~\ref{keys}.}

Move every wait-target probability to the group maximum $p$ and the go-target probabilities to the minimum. Taking $p\ge\epsilon$ and minimum $p-\epsilon$ loses nothing. The linear objective achieves its maximum at an endpoint. For independent draws the log product is concave and its derivative vanishes at the stated unclipped value. Pure groups are trivial. With arbitrary dependence the two marginal success probabilities of any conflicting pair sum to at most $1+\epsilon$. Their joint event has probability at most half that sum. To attain it, make all mixed cells correct on one common event of that probability and reverse every mixed target otherwise.

\paragraph{Repeated inputs with shared noise.}
Theorem~\ref{keys} permits separate success probabilities within a group for $\epsilon>0$. If each decision compares one common uniform random number to its own wait probability, an opposite pair is jointly correct only within an interval of length at most $\epsilon$. Align every such interval at $[0,\epsilon)$ to attain the bound for the whole panel. This coupling is more restrictive than arbitrary dependence. Ties and abstentions receive no success credit. Conditioning on readability alone invalidates unconditional bounds.

\section{Replaying the measurements}\label{engineering}
\paragraph{Scoring.} We report the number of complete successes on assigned sites or histories. An unresolved cell propagates through a conjunction unless another cell already fails. Numeric interactions require all four measurements. For the expanded public samples we bootstrap locations in 4,000 draws holding treatments paired. The test suite enumerates all 2,401 integer tables with entries from $-3$ to 3 and checks the monotone approximation against an independent calculation over the eight possible additive orders. For each order, half the largest inversion is sufficient. The running maximum of observations minus this tolerance is a feasible nondecreasing fit. Reversing one input reverses the interaction. Duplicating either row or column gives zero.

\paragraph{Continuous public bounds.}
The start is the ego origin. Use the stored command without extrapolation and the map connectors in that same frame, including continuations. The paths and targets share a map, so this is a test of available information. For each request enclose the passing stations between the union of certified pieces and its enlargement by all undecided pieces. Intersect the two sets of a site, then maximise coverage over common support by sweeping interval endpoints. The outer count bounds every station and a feasible witness attains it. On the original panel \Metric{PublicHard} requests fail everywhere. The stations achieving the optimal pair count span between \Metric{PublicLower} and \Metric{PublicUpper} mm. The comparison grid starts at zero and uses only integral centimetres. On the expanded panel increasing $m$ to 2 m leaves a certified interval from \Metric{PublicStricter} to \Metric{PublicEnd} m.

\paragraph{Public sample.} The \Metric{Freshcandidates} candidates are examined by descending map score with deterministic tie breaks. We exclude \Metric{Fresholdsites} overlapping original or donor candidates, \Metric{Freshgeometryfail} failing geometry and \Metric{Freshduplicates} later candidates near or from the same scene as a retained site. The closest retained locations are \Metric{Freshpeer} m apart and the distance to an original site is at least \Metric{Freshold} m. We interpolate four waypoints from the origin and search by 0.1 m decrements down to 9 m common forward depth. Both visible contacts must be at least 2.5 m from the competing path and both must lie on mapped drivable area. Each object has at least five pixels of clearance from the image border.

\paragraph{Image control.} The bus rule searches the known texture across widths and calls an object distant at widths below $800(2.5)/(18-1.7)$ pixels. For the marker we use normalised correlation at fixed width 124 or 125 pixels, requiring at least 0.90. Near and far widths match exactly per pair. Display translations place the original $1024\times576$ image inside a $1024\times768$ canvas. Every state is presented under each distinct offset. The calibrated test inverts the flat-ground projection at the bottom centre and asks whether the resulting point is within 2.25 m of the nearest path segment. The marker's physical size varies and its appearance is synthetic. Both are deliberate limitations of the information test.

\paragraph{Planner interface.} The v0.9.7 planner uses 40 updates at 20 Hz. We sample previously exposed frames only and use two virtual $512\times256$ views. A two-frame input and a backward speed estimate require 2.25 s of past coverage. Some exposures repeat. Maximum source age is \Metric{Freshclock} ms. We measure peak forward travel on the highest-weight plan through two seconds with interpolation at the endpoint. For the acceleration check we require both a possible crossing and a full stop strictly short of the line separately at terminal speed, the median over the last half second and the average over two seconds. If speed is $v$, remaining time after delay is $\tau$ and acceleration bound is $a$, full braking needs $v/a\le\tau$ and distance $v(2-\tau)+v^2/(2a)$. Crossing needs $2v+a\tau^2/2$ greater than line distance.

\paragraph{Memory intervention.} Let $y_{ij}$ be travel with the buffer and previous image from conditions $i,j$ respectively. Index 0 means last-frame appearance and 1 means projected history. The signed contribution of stored state is $(y_{10}-y_{00}+y_{11}-y_{01})/2$. Swapping buffer and previous image indices gives the other term. The effects add exactly to $y_{11}-y_{00}$. We also cross previous desired curvature independently over all four combinations.

\paragraph{Control separation.}
For the two projected values $u,v$, form $w=u+\|u\|(u-v)/\|u-v\|$ and replace $u$ by $\|u\|w/\|w\|$, exchanging roles for the other command. The control rotates by matching angles towards opposite directions on a random orthogonal axis. Stop requires less than three metres displacement and go at least three metres forward. Numerical arrival uses a minimum displacement of three metres, a four-metre endpoint ball and 1.5 m advantage. Each run uses sampling seed 23. These are interventions on conditioning values outside the usual interface.

\paragraph{Movie readout.}
For the added \Metric{FilmsTotal} Vista films we sample 25 frames at 50 denoising updates with guidance 2.5. We use the first 21 frames. The calibrated road reader matches 15 local ground patches for each of 20 steps, searching forward translation and yaw. It requires at least 16 supported steps and no three consecutive missing steps. A mask refuses correspondences inside the initial rectangle. A separate sparse tracker provides a sensitivity check. The projected real overlay uses recorded translation and yaw to warp a vertical plane. This does not model dynamic occlusion.

\begin{table}[t]
\centering
\caption{Generated films. Near signs count successes in the order free turn, blocked straight, blocked turn, free straight. Joint gives confirmed and unresolved counts among \Metric{PresurfaceTotal}. Post denotes an observer-only intervention.}\label{readout}
\small
\setlength{\tabcolsep}{3pt}
\newcommand{\observed}[2]{#1&\Metric{#2Cell0}&\Metric{#2Cell1}&\Metric{#2Cell2}&\Metric{#2Cell3}&\Metric{#2Joint} (\Metric{#2JointUnknown})&$\Metric{#2J}$\\}
\begin{tabular}{@{}lrrrrrr@{}}\toprule
Reader & $+$ & $-$ & $-$ & $+$ & Joint & $J$ (m)\\\midrule
\observed{Road}{Presurface}
\observed{Post}{Postsurface}
\observed{Masked}{Preexcluded}
\observed{Post}{Postexcluded}
\observed{Sparse}{Presparse}
\observed{Post}{Postsparse}
\bottomrule\end{tabular}
\end{table}

Table~\ref{readout} compares the three observers. The road interaction changes by $\Metric{Deltasurface}$ m \rangeval{\Metric{DeltasurfaceLo}}{\Metric{DeltasurfaceHi}} from post-generation to pre-generation intervention. On the original, fixed and projected versions of real drives the road reader has mean absolute errors of \Metric{RoadrawError}, \Metric{RoadcentralError} and \Metric{RoadprojectedError} m. The sparse tracker cannot resolve \Metric{SparseprojectedMissing} projected films.

\paragraph{Same movie, different decision.} Compare each near condition with its own request's clean forecast. Adding the object afterwards changes \Metric{DisplaycellsPass} of \Metric{DisplaycellsN} crossing decisions (\Metric{DisplaycellsUnknown} unresolved). Editing the initial image changes \Metric{GenerationcellsPass} (\Metric{GenerationcellsUnknown} unresolved). The former yields positive interaction at least as large as the latter at \Metric{PostAtLeastPass} sites (\Metric{PostAtLeastUnknown} unresolved).

\paragraph{Access and reproducibility.} The companion recomputes certificates, candidate bounds, sign tables and per-site controls without private imagery. With a separately obtained nuScenes copy the optional image program rebuilds both edits, reruns detection and reconstructs the reference poses and three-region controls. The six-world scoring interface retains missing measurements. Generating forecasts requires separate weights and data access. Raw proprietary footage remains restricted.

\section{What remains under mean additivity?}\label{weak}
For clarity, Theorem~\ref{laws} quantifies over marginal laws that \emph{admit} a coupling supported on the specified tables. A seed shared by a sampler supplies one coupling. It is neither necessary for a statement about marginals nor sufficient for that coupling to be additive. The nonlinear example $h(r+c)=\max(0,r+c)$ has nonzero interaction even without randomness.

\begin{proposition}[Distance to additive means]\label{meanonly}
For four fixed real laws $P_i$ with finite first moments let $j=\sum_i s_i\mathbb E_{P_i}Y/4$. Over all $Q_i$ with finite additive means on $\mathbb R$, the infimum of the average or maximum marginal total variation is zero. It is attained exactly when $j=0$. The minimum of the average or maximum marginal $W_1$ is $|j|$.
\end{proposition}
\begin{proof}
For $\delta>0$ arbitrarily small replace mass $\delta P_i$ by an atom of mass $\delta$ at $\mathbb E_{P_i}Y-s_i j/\delta$. Each change costs at most $\delta$ in total variation and cancels the interaction of the means across the table. Zero total variation forces equality of all four laws. For transport, average distance dominates the average absolute change in means, at least $|j|$ by the triangle inequality. Translating each law by $-s_i j$ attains both optima.
\end{proof}

If the forecast law itself is allowed to vary under any positive failure tolerance, taking the rare-event law in the main text for both $P$ and $Q$ yields zero for both distances. At zero tolerance its construction is unavailable and $j\ge d$. There is also a useful bounded version.

\begin{proposition}[Known range]\label{bounded}
Assume both families are supported on $[t-M,t+M]$ for $M\ge d>0$. Under the per-cell forecast premise of Theorem~\ref{laws} and additive means for $Q$, put $p=d/(M+d)$. The sharp lower bounds for both the mean and maximum distances are $(p-\alpha)_+$ in total variation and $(M+d)(p-\alpha)_+$ in transport.
\end{proposition}
\begin{proof}
The signed margin under $Q_i$ has mean at least $d-(M+d)\Pr_{Q_i}\{\mathrm{failure}\}$. The mean of these four expectations is zero. Hence failure probabilities average at least $p$. Event probabilities prove the variation claim. The same inequality for $P$ implies $j\ge d-(M+d)\alpha$. Apply Proposition~\ref{meanonly}. For equality put the signed margins on $\{d,-M\}$ with failure masses $\min(\alpha,p)$ and $p$ respectively. In particular zero is attainable when $\alpha\ge p$.
\end{proof}
When $d=0$ the closed margin constraint admits a constant table equal to the threshold. Strict signs still give the failure-count bounds of Theorem~\ref{laws} but arbitrarily small scaling rules out a positive transport bound.

\section{How an observer changes the theorem}\label{injectionproof}
\paragraph{Proof of Theorem~\ref{observe}.}
Write $B=\Phi-Y$ for the measurement residual on a fixed panel. Its source need not be statistically independent of either input. By linearity $J_\Phi=J_B$ under $J_Y=0$ and the two main effects add, proving the iff statement by Theorem~\ref{threshold}. If $\|B\|_\infty\le\eta$, then
\[
 |J_B|+|P_B|=\max_{\pm}|J_B\pm P_B|\le\eta .
\]
Each sum or difference is a signed half-difference of two entries. The same argument holds for $Q_B$. Thus
\[
 |J_\Phi|-\ell_\Phi
 =\max_{T=P,Q}\big(|J_B|-|T_Y+T_B|\big)
 \le\eta-\ell_Y .
\]
Equality holds for $B_{rc}=\eta rc$, which leaves both main effects fixed. A common nondecreasing function of additive scores cannot cause strict exclusion, even if it changes $J$. With the clean row repeated, a display artefact of arbitrarily small magnitude can already cause exclusion since $P_Y=0$.

\paragraph{Allow a different calibration for each obstruction.}
Let $d_r=\Phi_{r,+}-\Phi_{r,-}$. The distance in maximum norm to $h_r(z_c)$, each $h_r$ nondecreasing and the two latent levels free but common across worlds, is
\[
 \tfrac12\min_{\tau=\pm1}\max_r(-\tau d_r)_+
 = (|J_\Phi|-|Q_\Phi|)_+ .
\]
For fixed distinct levels retain only their sign $\tau$ in the minimum. For equal fixed levels use $\max_r|d_r|/2$. A wrong-order pair costs half its gap by the triangle inequality. Pooling that pair to its midpoint suffices, followed by interpolation in each row. This construction admits world-order reversals that preserve route order. It is stricter evidence against a change of scale to observe a route-order reversal. The calibrations here are local to a site.

\paragraph{A sharp temporal check.}
Let $X_i(u)$ denote line-relative progress sampled on a common grid, $Y_i=\max_u X_i(u)$ and $D=\max_{i,u\le v}(X_i(u)-X_i(v))$. For $e=\operatorname{sign}J_Y$ (take $+1$ at zero),
\[
 \max_u eJ_{X(u)}\ge |J_Y|-D/4 .
\]
Choose the later of the two peak times on the diagonal with $e s_i=+1$. One positive term is at its maximum, the other has lost at most $D$, and both negative terms can only help. For sharpness use positions $0$, $2+r+c$, $2-r-c$ and subtract the common line 3. Every time has zero interaction, yet peak margins equal $rc$ and $D=4$. The bound concerns synchronised estimates. It does not attribute the source of their motion.

\section{What the motion certificate protects}\label{cert}
\paragraph{Model and fit.}
Our fit scores geometric consensus as in RANSAC \citep{ransac}, enumerating the small set of proposals. In the spirit of robust location estimation \citep{huber}, we ask how many replacements a median can tolerate before the final decision changes. We use the front camera only. Each of 20 steps compares the later frame with its predecessor. Warp to the ground using intrinsics and rigid pose, subtract a Gaussian blur and normalise by local contrast. At nine bearings defined by lateral-to-forward ratios from $-0.48$ to $0.48$ in steps of $0.12$, match patches at forward stations $7.6,9,10.8,12.8$ m. For a patch at $p$ test the mapping
\[
 R_\theta p + d(\cos(\theta/2),\sin(\theta/2)).
\]
Search $d$ from $-0.4$ to 2 m every 0.025 m and yaw from $-8$ to $8$ degrees every 0.2 degrees. Keep local maxima with correlation above 0.17, excluding search boundaries. All 36 proposals may seed hypotheses. Only retained matches can support them. A proposal collects votes within one degree and 0.125 m. Rank by the smaller support at the first and last two depths, then number of distinct bearings, then total support. Ties use array order.

Under pure forward translation and a horizontal road, true ground points move a common longitudinal distance in the rectified view. A fronto-parallel screen approaching the camera scales rays about the image centre in a level pinhole model. Back-projected forward range relative to the camera scales by a common factor. Accordingly also fit $d_j=a(x_j-x_{\rm cam})$ by seeding $a$ from each individual match. A single constant cannot cover the two extremes of an exact screen if $|a|(12.8-7.6)>2(0.125)$. With per-vote error at most $\xi$, adding $2\xi$ to the right gives a sufficient separation condition. This only distinguishes ideal shapes on supported depths. If the alternative wins strictly and clears the noiseless separation threshold, remove its supporters once and refit the ground. Require two supporters per depth half and three distinct bearings in all. Use median yaw and median distance, with zero yaw for gaps. Project each retained distance along the initial axis using accumulated fitted yaw at mid-step. Their median is the projected step estimate even when the cosine is negative.

\paragraph{Identifiability limit.}
If one rigid surface fills the field of view, an appropriate inverse object motion in front of a fixed camera gives the same relative transforms, rays and pixels as a moving camera viewing that surface at rest. Those physical trajectories can disagree on crossing. No image-only decision can always distinguish them. Variable pitch, repeated road texture, suspension, skewed occlusion and multiple moving surfaces also violate the simplified model.

\begin{proposition}[Fixed-support breakdown]\label{breakdown}
Fix support, registration and projected headings. At step $t$ sort $n_t$ retained contributions in $[-C,C]$ as $z_{t,j}$ with one-based indices. Extend by $-C$ on the left and $C$ on the right. Write $p=\lfloor(n_t+1)/2\rfloor$, $q=\lceil(n_t+1)/2\rceil$. After at most $k$ replacements within the cap, the attainable extreme medians are
\[
 b_t^\pm(k)=\tfrac12(z_{t,p\pm k}+z_{t,q\pm k}).
\]
For an unsupported step use $[-C,C]$. With independent budgets $k_t$ the sharp lower and upper peaks are $\max_{0\le j\le20}\sum_{t\le j} b_t^\pm(k_t)$ respectively.
\end{proposition}
\begin{proof}
A replacement moves the rank count across any cut by at most one. Replacing the $k$ smallest values by $C$ or the $k$ largest by $-C$ attains the respective extreme for both pivots, saturating at the cap. Each partial sum and its maximum are coordinatewise nondecreasing. All lower endpoints can be realised simultaneously and so can all upper endpoints.
\end{proof}

Our intervals use $C=2$ m per 0.1 s of the observation grid. They certify the readout under the stated errors only. If a corrected vote table in the budget has residual error at most $\delta_t$ from the true projected increment, enlarge both bounds by $\sum_t\delta_t$ in the adverse direction. No such physical error budget is assumed measured here.

\paragraph{Minimum total edit count.}
For a nonnegative line $a$, initialise reachable displacement to zero at budget zero. To find whether any path avoids crossing, update
\[
 D_t(b)=\min_{0\le k\le b}
     \{D_{t-1}(b-k)+b_t^-(k)\}.
\]
Discard values above $a$ at each step by setting them to $+\infty$. Keeping only the smallest feasible prefix is exact since it can use every continuation of a larger one. The least reachable budget at the end permits no crossing. For crossing use maxima and upper endpoints without pruning, and take the least cost exceeding $a$ at any time. Saturated costs need not be extended. A gap consumes no edits. A cost of zero in both directions indicates unresolved motion. Equality is a non-crossing for this binary calculation and gives no strict wait margin in the four-cell test.

\paragraph{Temporal median.}
For at least eight supported steps let $T$ be 20 times the median of their medians. This proxy estimates travel under approximately stable forward motion. A reversal requires changing sufficiently many step medians. For an odd number $2j+1$ of valid steps the exact cost to exceed $a$ is the sum of the cheapest $j+1$ step costs to exceed $a/20$. For $2j$ valid steps enumerate a lower middle witness with value $v$ from one step's upper endpoints. Pay its least cost and that of the cheapest $j$ \emph{other} steps attaining values $w\ge v$ with $v+w>2a/20$. Minimise over witnesses. This suffices by the two middle ranks. Conversely an optimal attack can raise each affected median to its upper endpoint at the same budget. Its lower middle entry supplies an enumerated witness. Negating the votes and using the weak reverse inequality handles a change to non-crossing. This proves exactness including ties and the average of two middle entries. The costs count fitted values. A single object can corrupt many fits and change support itself.

\subsection{Arbitrary replacement of complete frames}\label{frames}
The previous result fixes the fit. We now allow changes to every pixel in selected input frames. The temporal median admits a stronger guarantee because each registration consumes only two consecutive frames, even though headings accumulate globally.

\begin{proposition}[Frame certificate]\label{framesuff}
Fix calibration, line and the assembled 21-frame grid. For a set $F$ of edited frame positions mark the steps touching $F$ as damaged, forming a set $D$ of at most $2|F|$ steps. Require eight supported steps outside $D$. At every such step $t$ retain its fitted signed distance $d_t$ and expand its original mid-step heading by
\[
 \pm 16^\circ\,|\{u\in D:u<t\}|.
\]
Take both extremes of $d_t\cos\theta$ over this interval. Leave untouched gaps absent. Give each damaged step the full range $[-2,2]$ m. Form $T^-$ and $T^+$ by taking 20 times the median of all lower and all upper endpoints respectively. If both are strictly on one side of the line for every $F$ of size $k$, with the required support, the original temporal decision is invariant to replacing any $k$ or fewer input frames.
\end{proposition}
\begin{proof}
Untouched pairs retain their supports and fitted motion. A damaged pair can change from $-8^\circ$ to $8^\circ$ yaw or vice versa at most, including a missing fit with zero yaw. Summing these bounds encloses the heading of each untouched pair. The projection extrema occur at endpoints or included multiples of $\pi$. Damaged steps can become invalid. Adding the smallest possible value weakly decreases the median, and adding the largest weakly increases it, for either parity. Thus filling all damaged positions at the adverse cap also bounds every deletion pattern. A smaller edit set extends to size $k$ by replacing frames with themselves.
\end{proof}

\begin{table}[t]
\caption{Stable correct / stable wrong / uncertified decisions over \Metric{Freshn} clips per row. The number of arbitrary input frames is varied. Fast uses an approaching foreground over the moving camera.}\label{framecounts}
\centering\small
\setlength{\tabcolsep}{3pt}
\newcommand{\framecounts}[2]{\Metric{Frame#1#2correct}/\Metric{Frame#1#2wrong}/\Metric{Frame#1#2open}}
\newcommand{\framecase}[2]{#1&\framecounts{#2}{1}&\framecounts{#2}{2}&\framecounts{#2}{3}\\}
\begin{tabular}{@{}lrrr@{}}
\toprule
Input & One & Two & Three\\\midrule
\framecase{Fixed scene}{Bare}
\framecase{Frozen + replay}{Park}
\framecase{Original drives}{Raw}
\framecase{Fast}{Fast}
\bottomrule\end{tabular}
\end{table}

The certificate is sufficient. Some angle and distance extremes cannot coexist. An unverified decision need not be vulnerable. We enumerate all positions, including consecutive edits and either endpoint (Table~\ref{framecounts}). Replacing up to three frames certifies at least \Metric{FramePark3correct} frozen decisions. On the unedited moving set even \Metric{FrameRaw3fn} wrong decisions survive the three-frame test. Changes before sampling or copying the initial frame can contaminate more positions than this guarantee covers. Persistent foreground occlusion over the entire sequence remains outside a small frame budget.

\section{Unedited cameras and synthetic controls}\label{stationary}
\paragraph{Selection without using observed motion.}
In nuScenes trainval we took 21 distinct front exposures nearest to a 10 Hz grid within 60 ms. Require less than 0.25 m maximum deviation, planar speed below 0.10 m/s on every adjacent native exposure, and at most $0.5^\circ$ heading deviation throughout. Among \Metric{Stopposescomplete} windows we found \Metric{Stopwindowstraffic} with a labelled moving road vehicle whose projected hull covers at least one road-patch centre at a key exposure. It must move at least 0.50 m between adjacent annotations, have visibility level 3 or 4 and at least three lidar returns. We also find \Metric{Stopwindowsempty} windows clear of nearby annotated actors over the tested areas. Distant or unlabelled traffic may remain.

Select the first eligible window in each scene, prioritising traffic, then require 25 m separation on each map. The \Metric{Stopsampledtraffic} traffic and \Metric{Stopsampledempty} control sites come from 47 logs. A matched subset pairs every control without replacement within city, day/night and rain categories. The largest displacement in the traffic set was under 4 cm. There are \Metric{Stopsubsetscrossorapproach} crossing or approaching cases and \Metric{Stopsubsetsoncenter} with central support under the projection check. All criteria used for screening are withheld from the motion readers.

At 5.1 m the three-region rule leaves \Metric{ReadTrafficthreeun} traffic cases unresolved, rising to \Metric{ReadShortthreeun} at 1 m. At the latter threshold at least one flank crosses on \Metric{Expershort} clips. For the two larger errors a projected moving hull covers at least half the affected flank during nearly all positive travel. These are associations using approximate bounding volumes. Neither the central nor the time-median rule gives a positive or unresolved result on either stopped group at either threshold.

\paragraph{An unsuccessful natural match.}
We sought starts with a stationary vehicle blocking the lane over five timestamps and a nearby clear comparison on another drive. There were \Metric{Roadsblockedwindows} such windows and \Metric{Roadsemptywindows} clear windows. Among \Metric{Roadsorientationmatchedpairs} same-map scene pairs within five degrees of heading, the closest was \Metric{Roadsminimummetres} m away. None met the two-metre matching rule. These stationary windows cannot supply the controlled four-cell comparison. Natural clips test observer specificity only.

\paragraph{Two moving foregrounds.}
The replay uses the vehicle's actual relative poses exclusively to animate the planar object on the frozen image. It intentionally supplies future information to the display. Independently, we set the plane's approach speed to 6 m/s with zero lateral movement, irrespective of the real poses. A fixed foreground and background give \Metric{ParkstillPass} central crossings. Moving the object with the recorded poses against a frozen background gives median apparent travel \Metric{ParkDistance} m \rangeval{\Metric{ParkDistanceLo}}{\Metric{ParkDistanceHi}}. Excluding matches centred inside the initial rectangle leaves \Metric{HidestraightPass} errors with \Metric{HidestraightMissing} unresolved. Sparse tracking leaves \Metric{TrackstraightPass} and \Metric{TrackstraightMissing} respectively. A rigid overlay can cover the road more completely than natural vehicles.

\begin{table}[t]
\caption{One repair, two tests. Top, true crossings recovered, false crossings and unresolved. The moving panel has \Metric{TruthPass} positives and \Metric{CenterFastN} negatives. Frozen has only negatives. Fast retains moving labels. Below, \Metric{DisplaycellsN} edited film cells and \Metric{Freshn} sites. Reversal refers to command order. Excl.\ + counts exclusions with $J>0$. Gap counts distances over 0.5 m. The last column counts four correct decisions at the original line.}\label{gaps}
\centering\small
\setlength{\tabcolsep}{2pt}
\newcommand{\triple}[1]{\Metric{Read#1tp}/\Metric{Read#1fp}/\the\numexpr\Metric{Read#1up}+\Metric{Read#1un}\relax}
\newcommand{\reader}[2]{#1 &\triple{Raw#2}&\triple{Park#2}&\triple{Fast#2}\\}
\begin{tabular}{@{}lrrr@{}}
\toprule
Readout & Moving & Frozen & Fast\\\midrule
\reader{Central}{center}
\reader{Three regions}{three}
\reader{Supported sum}{point}
\reader{All gaps}{gap}
\reader{All gaps + one}{one}
\reader{Time median}{typical}
\reader{Median + one}{typicalone}
\midrule
Display only & Flips & Reversals & Exclusions\\
Central & \Metric{CentralObsFlips} & \Metric{CentralObsReverse} & \Metric{CentralObsExclude}\\
Time median & \Metric{MedianObsFlips} & \Metric{MedianObsReverse} & \Metric{MedianObsExclude}\\
\midrule
All sites & Excl. + & Gap $>0.5$ & Passes\\
Central & \Metric{CentralObsPositive} & \Metric{CentralObsLarge} & \Metric{CentralObsAt_Fixed}\\
Time median & \Metric{MedianObsPositive} & \Metric{MedianObsLarge} & \Metric{MedianObsAt_Fixed}\\
\bottomrule
\end{tabular}
\end{table}

\paragraph{Reading Table~\ref{gaps}.}
The supported sum uses the central reader's completeness test and zero for its few gaps. All gaps means arbitrary bounded completions. Plus one also permits one arbitrary vote change at every supported step. A median decision is stable only if both endpoint medians give the same strict answer. Numerical ties within $10^{-9}$ m are unresolved for the interval tests. The trajectory and order diagnostics use $10^{-7}$ m to suppress round-off. The three-region rule requires all three strict signs to agree.

After seeing four pilot sites we fixed the depth competition. The gap results then motivated the temporal estimator, with its eight-step minimum fixed before scoring that estimator across the panel. These exploratory comparisons reuse the sites. Removing the first four sites leaves \Metric{Pilotcleanother} correct of 66 moving clips, \Metric{Pilotstraightmatchedparkedother} of 66 frozen and \Metric{Pilotstraightfastother} of 66 fast. Against the original reader on the full fast panel it corrects \Metric{Pilotstraightfastfixed} decisions but loses \Metric{Pilotstraightfastlost} previously correct ones. On the unedited moving set the minimum edit cost is \Metric{ReadRawtypicalminimum}, so large median costs do not guarantee individual stability.

\paragraph{Transfer to generated films.}
Among \Metric{Freshn} input panels, three-region agreement yields \Metric{RegionFilmsComplete} complete tables, \Metric{RegionFilmsPass} confirmed passes and \Metric{RegionFilmsUnknown} unresolved panels. The time median gives \Metric{FilmgeneratedMedianComplete} complete, \Metric{FilmgeneratedMedianPass} confirmed and \Metric{FilmgeneratedMedianUnknown} unresolved. The interval fit gives \Metric{FilmgeneratedRangeComplete}, \Metric{FilmgeneratedRangePass} and \Metric{FilmgeneratedRangeUnknown}. An incomplete table can still fail via another cell. The time median also confirms \Metric{FilmoverlayMedianPass} display-only successes. Generated films lack instrumented ground truth.

Peak and terminal mean interactions are $\Metric{PresurfaceJ}$ and $\Metric{Sequencegeneratedterminal}$ m before generation, $\Metric{PostsurfaceJ}$ and $\Metric{Sequenceoverlayterminal}$ m after. Holding the order of clean forecast readings fixed, separate monotone maps for each world are excluded at \Metric{Sequencegeneratedfixed} input and \Metric{Sequenceoverlayfixed} display sites. With free common order the overlap of \Metric{Sequencepairedboth} sites compares with \Metric{Sequencepairedexpected} under random overlap at fixed counts (upper hypergeometric tail \Metric{Sequencepairedoverlap_tail}). This exploratory reference assumes exchangeable sites, which camera and location differences can violate.

\paragraph{Does the change of target matter?}
Use 20 times the median increment of forward displacement in the initial frame, now from true poses. Against peak travel it gives no false positives or misses and mean absolute error \Metric{PoseError} m. The target change alone cannot explain the misses. In \Metric{DayN} scenes without a night tag the central and time-median readers each miss \Metric{DayMiss}/\Metric{DayPos}, correcting site 30 but losing 45. Mean absolute error falls from \Metric{CenterDay} to \Metric{TimeDay} m. In \Metric{NightN} scenes tagged night by the dataset the corresponding errors are \Metric{CenterNight} and \Metric{TimeNight} m. Misses rise from zero to \Metric{NightMiss}/\Metric{NightPos}. At sites 08, 13, 16, 29, 41 and 51 respectively, \Metric{ZeroAtA}, \Metric{ZeroAtB}, \Metric{ZeroAtC}, \Metric{ZeroAtD}, \Metric{ZeroAtE} and \Metric{ZeroAtF} fitted forward increments are below $10^{-9}$ m in magnitude. The association does not isolate illumination.

\paragraph{A representation limit.}
At 08 and 51 each of the twenty valid fitted triples matches its stationary counterpart in binary64 displacement and yaw and the support flag. With the same line, at most \Metric{CollideClips}/108 individual classifications can be right. At site 51 any common distance estimate incurs at least half the travel in worst-case error (about \Metric{NightFloor} m). This applies to the fitted triples alone. A post hoc rule can evade both collisions by reading just one extra bit. Predict crossing if any step has fewer than 36 retained votes. It detects \Metric{BitCross}/\Metric{TruthPass} crossings and rejects every static repeat without reading any motion values. It also fires on \Metric{BitBelow}/\Metric{CenterFastN} real non-crossings, \Metric{BitFrozen}/\Metric{Freshn} frozen foreground replays and \Metric{BitTraffic}/\Metric{Stopsampledtraffic} traffic and \Metric{BitEmpty}/\Metric{Stopsampledempty} clear stationary controls. The shortcut of Stage I recurs inside the observer.

\paragraph{Which reader wins?}
Central and median make \Metric{RawMistakes} and \Metric{MedMistakes} errors on the drives, \Metric{ParkstraightPass} and zero on the matched frozen replays. Weighting the latter by $w$ reverses their empirical ranking at $w=\Metric{PropMix}\%$. This is a design choice, not an estimate of real traffic frequencies. For display edits, resampling sites intact 50,000 times gives paired 95\% percentile intervals in percentage points of \rangeval{\Metric{FlipLower}}{\Metric{FlipUpper}} for the change in binary flips and \rangeval{\Metric{ExcludeLower}}{\Metric{ExcludeUpper}} for exclusions. The latter does not establish a population increase. All comparisons are exploratory.

\subsection{Can readers agree on an impossible drive?}\label{blind-splices}
We mixed generated films, real traversals, fixed-position rotations, foils and three-camera versus four-camera splices from incompatible trips. Two people, blind to route and treatment, chose either exit, still approaching, or unreadable. They matched on \Metric{ReadGlobal}/\Metric{ReadGlobalN} films, with Cohen's $\kappa=\Metric{ReadGlobalK}$ and a site interval of \rangeval{\Metric{ReadGlobalKLo}}{\Metric{ReadGlobalKHi}}. They agreed on a named exit on \Metric{FalseAgree}/\Metric{FalseAgreeN} splices. All \Metric{AlignedFront} choices matched the front view, displayed at four times the area of a side view. The physical reader certified \Metric{AlignedMachine}. A refusal to certify includes unresolved observations.

Only the first reader specified that an approach response could mean a rotating camera on a stationary vehicle. Both exports share a browser identifier. The organiser attested to separate answers without access to prior choices. This is supporting evidence about recognisability, with shared layout and references. A splice has no common vehicle trajectory, so agreement cannot establish one.

\section{Secondary checks and development evidence}\label{secondary}
\paragraph{Calibration transfer.}
Subtract the first nonconstant row from the detected contact row. A level camera ($70^\circ$ horizontal field, height 1.5 m, forward offset 1.7 m, centred principal point) solves the near decisions under all shifts at \Metric{Viewnominalnear} sites. An 18 m depth cutoff with lateral projection at the near station solves \Metric{Viewstationnear} near and \Metric{Viewstationpassed} full sites. Transferring the elementwise median ground projection from the other city's earlier sites (22 Boston, 10 Singapore) fails only for near objects on the straight road. Both transfer and row rules are exploratory. The latter still uses calibration for lateral position.

\paragraph{Additional feasibility checks.}
Vista solves \Metric{VistaSixJoint}/\Metric{VistaSixTotal} locations admitting both stop and go at 6 m/s$^2$, \Metric{VistaOffJoint}/\Metric{VistaOffTotal} with the control off the drivable map and \Metric{VistaPlannerJoint}/\Metric{VistaPlannerTotal} with planner history.

\paragraph{Which part of history matters?}
\begin{figure*}[t]
\centering\includegraphics[width=.975\textwidth]{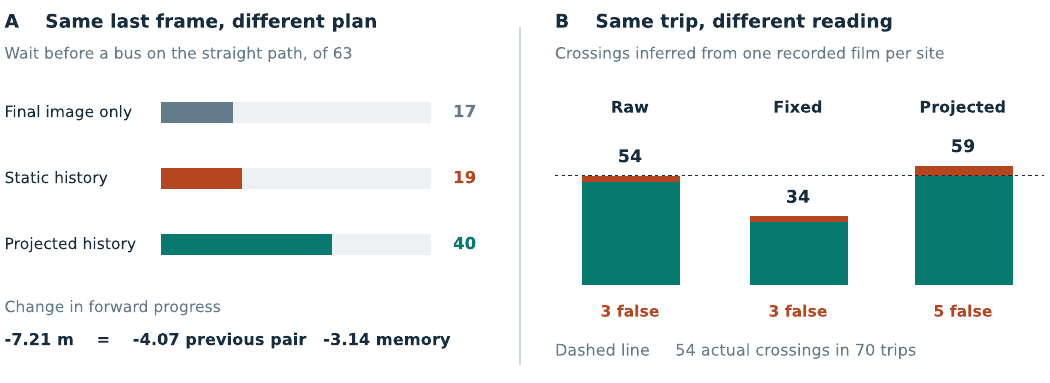}
\caption{\textbf{Whose motion changed?} Left, altering earlier visual evidence changes the planner's progress with the same terminal image. The previous image enters the final pair directly. Stored features and curvature carry earlier information. Right, the underlying trajectory is a recorded drive. Only the overlay supplied to the motion reader changes. The raw reader gets the correct count by cancellation of false positives and false negatives.}\label{motion}
\end{figure*}
At the final update, swap the preceding image, stored visual features and prior curvature between projected and last-frame-only runs, fixing the current image, speed and desire. Both intact corners reproduce the plans. Curvature alone has no effect here. Group it with stored features and average contributions across replacement orders (Figure~\ref{motion}).

For the straight request and a bus on that path, projection changes mean peak progress by $\Metric{Writetotal}$ m with interval \rangeval{\Metric{WritetotalLo}}{\Metric{WritetotalHi}}. The previous image accounts for $\Metric{Writeprevious}$ m and stored state for $\Metric{Writehistory}$ m. These signed contributions are measured differences under internal interventions. The hybrid states need not arise in normal driving.

\paragraph{Candidate support.}
Write $G$ for the smaller of the two maximum progresses in the go cells, and $W$ for the larger of the two minimum progresses in the wait cells. Progress is relative to the stipulated line. The best possible worst margin is $\min(G,-W)$, since the four choices are independent. Permitting a different common line at each location raises this to $(G-W)/2$. We checked both expressions against all $5^4$ selections per site.

No candidate goes on \Metric{ProposalGo} open turns or waits on \Metric{ProposalWait} blocked turns. These sets overlap at \Metric{ProposalOverlap} sites and cover the panel. Both straight decisions are feasible at \Metric{ProposalStraight} sites. Maximum open-turn progress exceeds minimum blocked-turn progress at just \Metric{ProposalOrder}, regardless of line.

\paragraph{The two-person check.}
Readers saw 30 forecasts and ten each of real drives, splices, rotations and failed-action foils (front $520\times300$, sides $260\times150$ pixels).
The two readers supplied categorical judgements of the displayed scene. They did not estimate physical travel. The splice can give conflicting evidence across views.

Qwen2.5-VL-7B-Instruct~\citep{qwenvl} received two references and frames $0,4,\ldots,28,31$. Across five layouts and both orders its top answer letter favoured the second reference on \Metric{Judgesecond}/\Metric{Judgen} trials, precluding adjudication.

\begin{table}[t]
\caption{Development only. Equal training update counts, standard sampling and filtering for teacher success. Pairs require both requests on one history. Single counts requests. Error is mean factual endpoint distance in metres.}\label{development}
\centering\small
\setlength{\tabcolsep}{3pt}
\newcommand{\devrow}[3]{#1 & #2 &\Metric{Snapshot#3Both}/\Metric{Snapshot#3BothN}&\Metric{Snapshot#3Single}/\Metric{Snapshot#3SingleN}&\Metric{Snapshot#3Own}\\}
\begin{tabular}{@{}rlrrr@{}}
\toprule Step & Training & Pairs & Single & Error\\\midrule
\devrow{200}{Standard}{Plain200}
\devrow{200}{Filtered}{Filter200}
\devrow{400}{Standard}{Plain400}
\devrow{400}{Filtered}{Filter400}
\bottomrule
\end{tabular}
\end{table}

\paragraph{Can the steering intervention be learned?}
An adapter scales navigation values in video attention by $1+g$. At update 400 we measure root mean square $g$ over seven layers, four calls and all heads. The filtered means are \Metric{SnapshotFilter400Fork} on 20 training junctions and \Metric{SnapshotFilter400Cruise} on 20 training cruises. Coefficients alone cannot establish success (Table~\ref{development}). The registered test requires both final weights at update 800.

\paragraph{A different domain.}
We test local action sensitivity in LingBot-VA~\citep{lingbot}, a manipulation model predicting video before actions in each chunk. Supply stationary wrist and gripper targets in the available action history, then track persistent block-centroid motion under two prompts. The fourth chunk has seen 80 such targets. A fixed command target does not ensure a physically stationary scene. The relative action signal peaks at layer \Metric{HeldPeakLayer}. After selecting a gain on four pilots, doubling historical action values in layers 21 to 25 clears \Metric{HeldBandClear} and adds \Metric{HeldBandNew} dual-motion events on \Metric{HeldBandNetN} common starts. This leaves \Metric{HeldBand}/\Metric{HeldBandN} starts showing motion under both prompts.

\paragraph{Local magnitude versus downstream influence.}
At the same noisy input, replay the last held chunk and change one band. Measure the norm of the change in the final guided video update divided by the original norm, averaging prompts within starts. For layers 11 to 15 versus 21 to 25, the former have the larger local relative write on only \Metric{HeldLower}/\Metric{HeldLowerN} non-pilot starts but the larger first-call output effect on \Metric{WinsGain0}/\Metric{WinsGain0N}. The median ratio of output effects under doubling is \Metric{ImpactGain0} \rangeval{\Metric{ImpactGain0Lo}}{\Metric{ImpactGain0Hi}} at call zero, \Metric{ImpactGain5} at call five and \Metric{ImpactGain20} at call twenty. Replacing the action keys and values with those from predicted moving actions under the same visual history gives an initial ratio of \Metric{ImpactSwap0} \rangeval{\Metric{ImpactSwap0Lo}}{\Metric{ImpactSwap0Hi}}. This refutes ranking these interventions by local write size. The experiment measures propagation at fixed inputs and establishes no shared mechanism with the driving systems.

\end{document}